\documentclass[10pt,letterpaper]{article}
\newcommand{\MethodTitle}{Center Then Whiten}
\newcommand{\TaskTitle}{Benchmarking Frozen ViTs on Dense Matching}
\newcommand{\PaperTitle}{\MethodTitle: \TaskTitle}
\usepackage[OT1]{fontenc}

\usepackage{microtype}
\usepackage{graphicx}
\usepackage{subcaption}
\usepackage{booktabs}
\usepackage{hyperref}

\usepackage[preprint]{icml2027}
\hypersetup{pdfsubject={Dense correspondence with frozen vision transformers}}
\usepackage{tikz}

\usepackage{amsmath}
\usepackage{amssymb}
\usepackage{mathtools}
\usepackage{amsthm}
\usepackage[capitalize,noabbrev]{cleveref}

\theoremstyle{plain}
\newtheorem{theorem}{Theorem}[section]
\newtheorem{proposition}[theorem]{Proposition}
\newtheorem{lemma}[theorem]{Lemma}
\newtheorem{corollary}[theorem]{Corollary}
\theoremstyle{definition}
\newtheorem{definition}[theorem]{Definition}

\theoremstyle{remark}

\usepackage{placeins}  %

\newcommand{\R}{\mathbb{R}}
\newcommand{\E}{\mathbb{E}}
\newcommand{\tr}{\operatorname{tr}}
\newcommand{\Cov}{\operatorname{Cov}}
\newcommand{\diag}{\operatorname{diag}}
\newcommand{\Sbar}{\bar\Sigma}

\newcommand{\ccw}{\emph{Center Then Whiten}}
\newcommand{\ccbs}{common-basis standardization}

\definecolor{MethodAccent}{HTML}{E4003C}
\definecolor{MastheadSlate}{HTML}{405064}
\newcommand{\MethodLabel}{\textcolor{MethodAccent}{\MethodTitle}}
\definecolor{ReadBlue}{HTML}{245F94}
\definecolor{ReadInk}{HTML}{15212E}
\definecolor{ReadSlate}{HTML}{465565}
\definecolor{ReadFog}{HTML}{C4D0DC}
\definecolor{ReadRust}{HTML}{A63D19}
\definecolor{ReadRule}{HTML}{6D8296}
\ifdefined\ConferenceLayout\else
  \hypersetup{colorlinks=true,linkcolor=ReadBlue,urlcolor=ReadBlue,citecolor=ReadBlue,
     pdftitle={\PaperTitle},pdfauthor={Luca Scharr, Pablo Acuaviva, Paolo Favaro}}
  \DeclareCaptionFont{readlabel}{\color{ReadBlue}\bfseries}
\fi
\makeatletter
\def\CT@arc@{\ifdim\@thisrulewidth<.6pt\color{ReadRule}\else\color{ReadBlue}\fi}
\makeatother
\newcommand{\scorehead}[1]{\textcolor{ReadBlue}{\textbf{#1}}}
\renewcommand{\algorithmicrequire}{\textcolor{ReadBlue}{\textbf{Input}}}
\renewcommand{\algorithmicensure}{\textcolor{ReadBlue}{\textbf{Output}}}
\makeatletter
\newcommand{\fs@research}{%
  \def\@fs@cfont{\bfseries\color{ReadBlue}}\let\@fs@capt\floatc@ruled
  \def\@fs@pre{{\color{ReadBlue}\hrule height.74pt}\kern 3pt}%
  \def\@fs@post{\kern 3pt{\color{ReadRule}\hrule height.48pt}}%
  \def\@fs@mid{\kern 3pt{\color{ReadFog}\hrule height.43pt}\kern 3pt}%
  \let\@fs@iftopcapt\iftrue}
\floatstyle{research}\restylefloat{algorithm}
\makeatother
\definecolor{PatchBlue}{HTML}{2567A4}
\definecolor{PatchOrange}{HTML}{C05C32}
\definecolor{RawBar}{HTML}{999FA6}
\definecolor{RawLine}{HTML}{666D78}

\newcommand{\querymark}[2]{\draw[draw=PatchBlue,line width=1.04pt,fill=white] (#1,#2) circle (2.5pt);}
\newcommand{\wrongmark}[2]{\draw[shift={(#1,#2)},draw=PatchBlue,line width=1.65pt] (-2,-2)--(2,2) (-2,2)--(2,-2);}
\newcommand{\truemark}[2]{\fill[shift={(#1,#2)},PatchOrange] (0,3.3)--(3.3,0)--(0,-3.3)--(-3.3,0)--cycle;}
\newcommand{\originmark}[2]{\draw[shift={(#1,#2)},draw=ReadInk,line width=.85pt] (-2.6,0)--(2.6,0) (0,-2.6)--(0,2.6);}
\newcommand{\patchgrid}[2]{%
  \begin{scope}[shift={(#1,#2)}]
  \fill[ReadFog!12] (0,0) rectangle (40,24);
  \foreach \i in {8,16,24,32}{\draw[ReadFog,line width=.42pt] (\i,0)--(\i,24);}
  \foreach \i in {8,16}{\draw[ReadFog,line width=.42pt] (0,\i)--(40,\i);}
  \draw[ReadRule,line width=.55pt] (0,0) rectangle (40,24);
  \end{scope}}

\icmltitlerunning{Center Then Whiten for Dense Matching}

\begin{document}
\renewcommand{\today}{December 30, 2026}

\twocolumn[
  \icmltitle{\texorpdfstring{\MethodLabel: \TaskTitle}{\PaperTitle}}

  \begin{icmlauthorlist}
    \icmlauthor{Luca Scharr}{unibe}
    \icmlauthor{Pablo Acuaviva}{unibe}
    \icmlauthor{Paolo Favaro}{unibe}
  \end{icmlauthorlist}

  \icmlaffiliation{unibe}{Computer Vision Group, University of Bern, Switzerland}

  \icmlkeywords{representation evaluation, whitening, dense correspondence, vision transformers, frozen features}

  \icmlcorrespondingauthor{Luca Scharr}{\href{mailto:luca.scharr@unibe.ch}{luca.scharr@unibe.ch}}
  \vskip 12pt
  {
\noindent\begin{minipage}{\textwidth}
\centering
\colorlet{hBlue}{PatchBlue}
\colorlet{hOrange}{PatchOrange}
\definecolor{hGrid}{HTML}{D5DCE2}
\newcommand{\cellview}[7]{%
  \node[anchor=center] at (#1,#3) {\includegraphics[viewport=#5,clip,width=94pt]{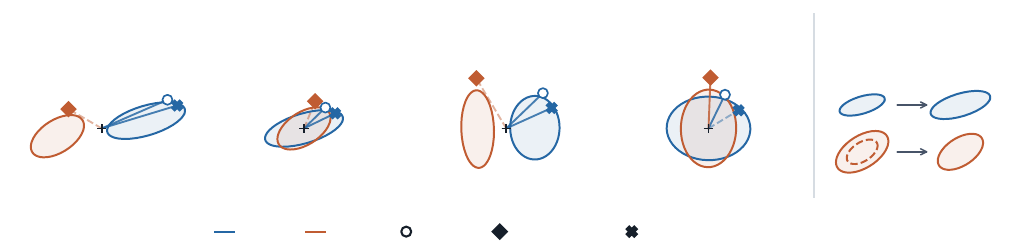}};
  \node[anchor=center,font=\rmfamily\bfseries\fontsize{10.1}{11}\selectfont] at (#1,#2) {#6};
  \node[anchor=center,font=\rmfamily\fontsize{8.85}{10}\selectfont] at (#1,#4) {#7};}
\resizebox{.94\linewidth}{!}{%
\begin{tikzpicture}[x=1pt,y=1pt,inner sep=0pt,outer sep=0pt,text=ReadInk,font=\rmfamily\small]
\path[use as bounding box] (0,0) rectangle (488,194);
\patchgrid{2}{169}\querymark{14}{181}
\draw[ReadRule,line width=.7pt,->] (46,181)--(56,181);
\patchgrid{60}{169}\wrongmark{72}{181}\truemark{88}{189}
\querymark{112}{187}\node[anchor=west] at (119,187) {Query};
\originmark{112}{175}\node[anchor=west] at (119,175) {Origin};
\truemark{165}{187}\node[anchor=west] at (172,187) {True match};
\wrongmark{165}{175}\node[anchor=west] at (172,175) {Unrelated patch};
\draw[hGrid,line width=.48pt] (0,163)--(252,163);
\draw[hGrid,line width=.42pt] (127,1)--(127,158);
\draw[hGrid,line width=.42pt] (0,84)--(252,84);
\cellview{62}{152}{123}{93}{3.8 31.7 93.8 86.9}{Raw cosine}{\textcolor{ReadSlate}{Unrelated patch wins}}
\cellview{192}{152}{123}{93}{100.9 31.7 190.9 86.9}{Center only}{\textcolor{ReadSlate}{Unrelated patch wins}}
\cellview{62}{74}{35}{4.6}{198.0 31.7 288.0 86.9}{Whiten only}{\textcolor{ReadSlate}{Unrelated patch wins}}
\cellview{192}{74}{35}{4.6}{295.1 31.7 385.1 86.9}{\MethodLabel}{\textbf{True match wins}}
\newcommand{\winnerarc}[5]{%
  \begin{scope}[shift={(#1,#2)}]
    \fill[ReadInk,opacity=.135] (0,0)--(#3:#5pt) arc[start angle=#3,end angle=#4,radius=#5pt]--cycle;
    \draw[ReadInk,line width=.88pt,preaction={draw=white,line width=1.38pt}] (#3:#5pt) arc[start angle=#3,end angle=#4,radius=#5pt];
  \end{scope}}
\winnerarc{62.035}{123.032}{16.881}{23.515}{21.0}
\winnerarc{192.018}{123.032}{25.894}{44.182}{9.0}
\winnerarc{62.000}{35.032}{24.271}{43.870}{13.0}
\winnerarc{191.982}{35.032}{63.916}{87.749}{10.0}
\wrongmark{16}{93}\wrongmark{146}{93}\wrongmark{16}{4.6}\truemark{151}{4.6}
\node[font=\rmfamily\bfseries\fontsize{11}{11}\selectfont] at (396,181) {DINOv3 on ScanNet-1500};
\begin{scope}[shift={(277,0)}]
\foreach \s in {40,45,50,55,60}{
  \draw[hGrid,line width=.40pt] (29,{24+5.0*(\s-35)})--(209,{24+5.0*(\s-35)});
  \draw[ReadInk,line width=.46pt] (27,{24+5.0*(\s-35)})--(29,{24+5.0*(\s-35)});
  \node[anchor=east] at (24,{24+5.0*(\s-35)}) {\s};}
\draw[ReadInk,line width=.55pt] (29,168)--(29,24)--(209,24);
\node[rotate=90,font=\rmfamily\fontsize{9.5}{11}\selectfont] at (5,96) {Recall at 10 px (\%)};
\foreach \x/\ln in {55/on,183/off}{
  \draw[ReadInk,line width=.46pt] (\x,24)--(\x,21.5);
  \node[font=\rmfamily\fontsize{9.7}{11}\selectfont] at (\x,10) {LayerNorm \ln};}
\foreach \x/\raw/\fixed/\gain in {55/39.04/58.68/50.3,183/48.87/58.62/20.0}{
  \draw[ReadRule,line width=.88pt,->,>=stealth] (\x,{29+5*(\raw-35)})--(\x,{19+5*(\fixed-35)});
  \node[fill=white,inner sep=1.8pt,font=\rmfamily\bfseries\fontsize{11.3}{12}\selectfont] at (\x,{24+2.5*(\raw+\fixed-70)}) {+\gain\%};}
\draw[RawLine,line width=1.2pt,dash pattern=on 3.2pt off 2.4pt]
  (55,{24+5.0*(39.04-35)})--(183,{24+5.0*(48.87-35)});
\draw[MethodAccent,line width=1.6pt] (55,{24+5.0*(58.68-35)})--(183,{24+5.0*(58.62-35)});
\foreach \x/\raw/\fixed in {55/39.04/58.68,183/48.87/58.62}{
  \fill[RawLine] ({\x-3},{24+5.0*(\raw-35)-3}) rectangle ({\x+3},{24+5.0*(\raw-35)+3});
  \node[fill=white,inner sep=.65pt,font=\rmfamily\fontsize{9.5}{10.5}\selectfont] at (\x,{24+5.0*(\raw-35)-10}) {\raw};
  \fill[MethodAccent] (\x,{24+5.0*(\fixed-35)}) circle (3.15pt);
  \node[fill=white,inner sep=.65pt,font=\rmfamily\fontsize{9.5}{10.5}\selectfont] at (\x,{24+5.0*(\fixed-35)+10.75}) {\fixed};}
\node[fill=white,inner sep=1.1pt,text=ReadSlate,font=\rmfamily\fontsize{9.8}{11}\selectfont] at (119,49) {Raw cosine};
\node[fill=white,inner sep=1.1pt,font=\rmfamily\bfseries\fontsize{10.4}{11}\selectfont] at (119,132) {\MethodLabel};
\end{scope}
\end{tikzpicture}%
}
\captionsetup{hypcap=false,skip=13pt}
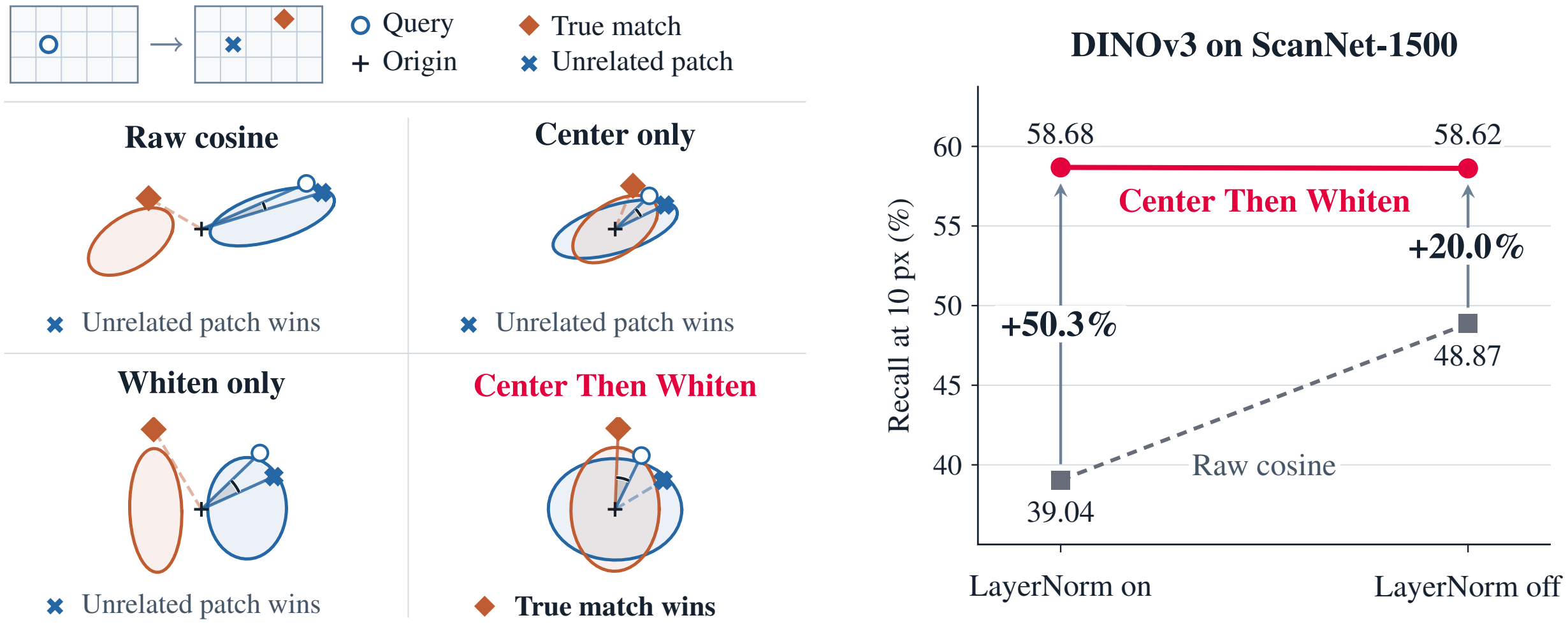
\captionof{figure}{\textbf{The gap between the displayed ScanNet recalls falls from $9.83$ to $0.06$ percentage points.}
The arc at the origin ($+$) marks the smaller angle to the query. In this example, only centering followed by whitening selects the true match over unrelated content at the query's location in another image. Arrows at right show gains relative to each export's raw cosine recall at 10 pixels.}
\label{fig:hero}\label{fig:alignment}\label{fig:teaser}
\end{minipage}
}%
  \vskip 9pt
]

\printAffiliationsAndNotice{}

\begin{abstract}
Finding the same point in two views of a scene is a natural test of a vision model.
Yet cosine matching with frozen vision transformers can favor unrelated points simply because they occupy the same image location.
Consider how DINOv2 and DINOv3 compare on two dense matching benchmarks, NAVI and SPair-71k.
DINOv3 scores slightly higher on both if we extract its features before final normalization and lower if we extract them afterward.
Subtracting each location's mean feature over unlabeled images removes both reversals.
Even then, rescaling one feature axis can change a match.
We prove that whitening the centered features preserves angles on the fitted span under any shared invertible linear change of coordinates, provided we refit on the same images.
On ScanNet-1500, the two DINOv3 exports differ by $9.8$ percentage points with raw cosine.
With \emph{Center Then Whiten}, the largest observed gap across three benchmarks and four calibration samples is $0.14$ points.

\end{abstract}

\section{Introduction}\label{sec:intro}

Mark the center of a bicycle's front wheel in a photograph.
Finding that point in another view helps reconstruct the bicycle in 3D.
Finding the corresponding point on another bicycle lets us transfer the annotation.
In both cases, the match should follow the wheel across the image.

Dense matching lets us compare pretrained vision transformers (ViTs) on both tasks without fitting a predictor.
A common test matches patches by the cosine similarity of their frozen features \citep{elbanani2024probe3d,simeoni2025dinov3}.
With the matcher fixed, we might credit a higher score to what the encoder learned.

On NAVI, we match points across views of one object.
DINOv3 leads DINOv2 by $0.36$ percentage points when we extract DINOv3 features just before the final layer normalization (LayerNorm).
Extracting them just afterward puts it $1.53$ points behind.
The same reversal occurs across instances on SPair-71k (\cref{tab:main}).

When the wheel moves, \emph{raw cosine} can favor the patch now at its old location (\cref{fig:hero}).
A shared offset can make the features of unrelated patches there point in similar directions.
Subtracting each location's mean feature over unlabeled images puts DINOv3 ahead on both tasks with or without LayerNorm.

\begin{samepage}
Why whiten if centering already removes the reversals?
Consider two \emph{readouts}, each transforming the features before matching them by cosine.
On SPair, standardizing each channel at each location keeps DINOv3 ahead. Whitening the centered features jointly puts DINOv2 narrowly ahead.
Both readouts bring the two DINOv3 scores within a tenth of a point. Agreement across exports cannot tell us which readout to use.
\par
\end{samepage}

We propose a criterion based on what a downstream predictor can undo.
Replace the first feature channel by the sum of the first two, leaving the second unchanged. A linear layer can subtract the second channel again and make exactly the same predictions.
Even after standardizing each channel, a cosine matcher can now choose a different patch.
More generally, a linear predictor with shared weights and a bias at each grid cell can absorb any shared invertible change of basis and any shift specific to a cell.

To test whether the ranking depends on these choices, we report \emph{Center Then Whiten} alongside raw cosine.
We subtract each cell's mean and whiten with one covariance pooled over the residuals, using unrelated images without correspondence labels.
We prove that refitting on the same images preserves angles on the fitted span under these changes and show when this requirement uniquely determines the scores (\cref{sec:inv}).
Even knowing every cell covariance cannot resolve arbitrary rotations applied independently at each cell (\cref{sec:boundary}).

Returning to NAVI, DINOv3 with LayerNorm now scores $2.33$ points above DINOv2.
On ScanNet, the gap between DINOv3 exports falls from $9.83$ to $0.06$ points (\cref{fig:hero}).
LayerNorm depends on each token, and the ScanNet exports also use different implementations.
These results test how far the stability extends beyond the theorem (\cref{sec:experiments}).

\section{Related Work}\label{sec:related}

\paragraph{Comparing frozen encoders.}
On NAVI, DINOv3 follows Probe3D \citep{elbanani2024probe3d} and reports each encoder's better score with or without final LayerNorm \citep[Appendix~D.3]{simeoni2025dinov3}.
That maximum hides whether the same encoder leads in both settings.
On SOCO, the gap between DINOv2 and DINOv3 narrows under a supervised linear probe \citep{duenkel2026soco}.
We compare both exports with the same matcher.

\paragraph{When position helps.}
Denoising ViT learns to separate a positional component from image content \citep{yang2024dvt}. INSID3 projects out directions estimated from noise \citep{insid3}.
Using the decomposition of \citet{doshi2026bfd}, \citet{pujolvidal2026where} improve DINOv3 matching on SPair by centering unit vectors at each location.
Yet suppressing position can hurt matching across nearby views \citep{arteaga2026where}.
We center before unit normalization and shift identical content to vary displacement directly.

\paragraph{Why center first?}
SimpleShot uses global centering before unit normalization \citep{wang2019simpleshot}. Whitening is common in retrieval \citep{jegou2012whitening}, descriptor evaluation \citep{balntas2017hpatches} and SPair matching \citep{meng2026diffusion}. It has also been proposed for zero-shot evaluation \citep{anon2027rethinking}.
With full-rank covariance, unregularized global whitening preserves inner products under shared invertible affine changes \citep{svendsen2026whitened}.
Offsets that vary by location can still change the covariance. Subtracting them after whitening leaves their influence on the metric.
Centering first lets us pool variation within locations, as in within-class covariance normalization \citep{hatch2006wccn}.
We derive when these statistics uniquely determine the cosine scores and which changes they cannot resolve (\cref{sec:inv,sec:boundary}).

\section{Method}\label{sec:method}

We want to choose a readout before seeing any benchmark matches. We first identify a source of positional bias, then ask which coordinate changes should preserve \emph{every} pairwise score.

\subsection{How position enters a match}\label{sec:stats}\label{sec:margin}

An encoder maps image $x$ to tokens $\phi_p(x)\in\R^D$ on a grid $\mathcal P$ of $N$ cells.
For a query at $p$ and a second image $x'$, raw cosine chooses the nearest unit vector,
\begin{equation}\label{eq:match}
  \hat q=\arg\min_{q}\Big\|\tfrac{\phi_p(x)}{\|\phi_p(x)\|}-\tfrac{\phi_q(x')}{\|\phi_q(x')\|}\Big\|
\end{equation}
where $q$ indexes candidate cells and both tokens are nonzero.
The true match $q^\ast$ can move away from $p$ even though some of the feature stays tied to the grid.

To isolate what repeats across images, estimate the mean $m_p=\E_x\phi_p(x)$ at each cell.
With $\mu=\E_p m_p$ the uniform grid average, write
\begin{equation}\label{eq:decomp}
  \phi_p(x)=\mu+b_p+e_p(x),
\end{equation}
where $b_p=m_p-\mu$ is a fixed offset and $e_p(x)=\phi_p(x)-m_p$ is the residual.
The offset can encode regularities of the images as well as of the encoder.
For $\Sigma_p=\Cov_x(e_p)$ and a uniform cell $P$ independent of $x$, the total covariance $\Sigma=\Cov(\phi_P(x))$ splits as
\begin{equation}\label{eq:totalcov}
  \Sigma=\underbrace{\E_p\Sigma_p}_{\Sbar}+\underbrace{\E_p b_pb_p^\top}_{\Sigma_{\mathrm{pos}}},\qquad
  \rho=\frac{\tr\Sigma_{\mathrm{pos}}}{\tr\Sigma}.
\end{equation}
Here $\rho$ is the share of variance due to location. Whitening first would retain this variation in the metric even after mean subtraction (\cref{app:ltc}).

To see why that matters, compare a distractor $q$ with $q^\ast$ before unit normalization.
For a shared map $L$ (identity for raw features), define the squared-distance margin
\begin{equation}\label{eq:candidate-margin}
\begin{split}
  \Delta_{pq}(x,x')&=\|L(\phi_p(x)-\phi_q(x'))\|^2\\
  &\quad-\|L(\phi_p(x)-\phi_{q^\ast}(x'))\|^2,
\end{split}
\end{equation}
so a positive margin favors the match.
Under a pair law $\mathcal L$ with $p$ matching $q^\ast$, assume that each residual retains its single-image mean and covariance.
With $\Gamma_{pj}=\Cov_{\mathcal L}(e_p(x),e_j(x'))$, expanding the squares gives (\cref{app:margin})
\begin{equation}\label{eq:margin}
\begin{aligned}
  \E_{\mathcal L}[\Delta_{pq}]&=B_{pq}+H_{pq}+S_{pq},\\
  B_{pq}&=\|L(b_p-b_q)\|^2-\|L(b_p-b_{q^\ast})\|^2,\\
  H_{pq}&=\tr\big(L(\Sigma_q-\Sigma_{q^\ast})L^\top\big),\\
  S_{pq}&=2\tr\big(L(\Gamma_{pq^\ast}-\Gamma_{pq})L^\top\big).
\end{aligned}
\end{equation}
Here $H$ compares candidate variances. After applying $L$, $S$ favors the candidate with the larger expected inner product with the query residual.
Only the offsets enter $B$.
For unrelated content in the original cell $q=p$,
\[
 B_{pp}=-\|L(b_p-b_{q^\ast})\|^2\leq 0.
\]
The farther the two offsets separate, the larger the advantage for the distractor.
Subtracting $m_p$ at each cell removes $B$.
Unit normalization changes the moments in this calculation (\cref{app:cos-margin}), so we test the prediction with displaced crops in \cref{sec:exp-mech}.

\subsection{From a predictor to an invariance criterion}\label{sec:reproj}

After centering, the choice of $L$ still determines which directions count.
We make the choice explicit by specifying both the movable origin and the metric in \cref{fig:hero}.

\begin{definition}\label{def:reproj}
A \emph{correction} is a family of affine maps $T_p(\phi)=L_p(\phi-o_p)$.
It is \emph{position-independent} if all cells use the same $L_p$ and $o_p$.
\end{definition}

The matcher now maximizes
\begin{equation}\label{eq:score}
  s_T(p,q)=\frac{\langle T_p(\phi_p(x)),\,T_q(\phi_q(x'))\rangle}{\|T_p(\phi_p(x))\|\,\|T_q(\phi_q(x'))\|}.
\end{equation}
\begin{definition}\label{def:posinv}
A correction is \emph{invariant} under a group of feature transformations if refitting it to the transformed statistics preserves every score in \cref{eq:score} defined both before and after the change.
\end{definition}

We consider four nested groups with invertible linear parts and $s_p>0$. With full-rank cell covariances, means and covariances suffice for the first three.
\begin{center}
\resizebox{.99\linewidth}{!}{%
\begin{tikzpicture}[x=1pt,y=1pt,inner sep=0pt,font=\small]
\draw[ReadBlue,line width=.9pt] (0,38)--(189,38);
\draw[ReadRust,line width=.9pt,dashed] (196,38)--(256,38);
\foreach \x/\grp/\map/\desc/\col in {
  28/{\mathcal G_1}/{A\phi+c}/{Global}/ReadBlue,
  92/{\mathcal G_2}/{A\phi+c_p}/{Cell shift}/ReadBlue,
  156/{\mathcal G_2^+}/{s_p A\phi+c_p}/{Cell gain}/ReadBlue,
  226/{\mathcal G_3}/{A_p\phi+c_p}/{Cell basis}/ReadRust}{
\node[text=\col] at (\x,27) {$\grp$};
\node[text=ReadInk] at (\x,12) {$\map$};
\node[text=\col,font=\small\bfseries] at (\x,-3) {\desc};}
\foreach \x in {60,124,191}{\node[text=ReadSlate] at (\x,27) {$\subsetneq$};}
\end{tikzpicture}}
\end{center}
\paragraph{One bias for the grid ($\mathcal G_1$).}
A predictor $W\phi+d$ can absorb $\phi'=A\phi+c$ for any invertible $A$ by using weights $WA^{-1}$ and bias $d-WA^{-1}c$.
Raw cosine preserves scores for every distribution only when $c=0$ and $A$ is scaled orthogonal.
Global whitening closes this gap \citep{kessy2018}.

\begin{proposition}[Shared coordinates]\label{prop:inv}
Let $\Sigma$ be positive definite.
Under $\mathcal G_1$, with transformed moments $\mu',\Sigma'$, one orthogonal $Q$ satisfies
\begin{equation}\label{eq:whitening-invariance}
  (\Sigma')^{-1/2}(\phi'-\mu')=Q\,\Sigma^{-1/2}(\phi-\mu).
\end{equation}
\end{proposition}

Indeed, $Q=(A\Sigma A^\top)^{-1/2}A\Sigma^{1/2}$ satisfies $QQ^\top=I$.
Thus the same orthogonal map acts on every token.

\paragraph{One bias per cell ($\mathcal G_2$).}
Allow the predictor a separate $d_p$ to absorb $b_p$.
The same substitution now accommodates $\phi'_p=A\phi_p+c_p$ with arbitrary cell shifts.
For a common $Q$, subtract the cell means first. The residuals transform as $Ae_p$ and their pooled covariance as $A\Sbar A^\top$.
Whitening by the total $\Sigma$ would let the shifts back into the metric through $\Sigma_{\mathrm{pos}}$.

\subsection{Center Then Whiten on a finite sample}\label{sec:inv}

The population argument assumes an inverse that may fail to exist, for example after LayerNorm.
For $n$ unlabeled images let $\hat m_p$ be each sample mean and $e_{pi}=\phi_p(x_i)-\hat m_p$.
We define \ccw{} by
\begin{equation}\label{eq:fixed-readout}
  \hat S=\frac{1}{nN}\sum_{p,i} e_{pi}e_{pi}^\top,\qquad
  z_p=\hat S^{-1/2}(\phi_p-\hat m_p).
\end{equation}
The inverse root acts on the range of $\hat S$ and is zero on its orthogonal complement.

\begin{theorem}[Refitting on the same images]\label{thm:fixed}
Transform every token by $\phi_p\mapsto A\phi_p+c_p$ with $A$ invertible and recompute \cref{eq:fixed-readout} on the same calibration images.
For any two nonzero residuals in the range of $\hat S$, the cosine between their whitened vectors is the same in both fits.
\end{theorem}

\begin{proof}
The new mean is $A\hat m_p+c_p$, so every residual becomes $Ae$ and the new covariance is $A\hat S A^\top$.
Write $\hat S=FF^\top$ with $F$ of full column rank.
Any residual in the range has the form $Fu$.
For any full-column-rank $B$, the columns of $(BB^\top)^{-1/2}B$ are orthonormal, as its thin singular value decomposition shows.
Apply this identity to $B=F$ and $B=AF$.
The whitened inner product of two residuals with coordinates $u,v$ is $u^\top v$ in both fits.
Norms and hence cosines agree.
\end{proof}

\begin{algorithm}[t]
\caption{Compare raw cosine with \ccw{}}
\label{alg:fixed}
\begin{algorithmic}[1]
\raggedright
\REQUIRE Frozen encoder, $n$ unlabeled images, $N$ grid cells, benchmark pairs and one matching protocol.
\STATE Accumulate $s_p=\sum_i\phi_p(x_i)$ at each cell and one shared matrix $H=\sum_{p,i}\phi_p(x_i)\phi_p(x_i)^\top$.
\STATE Set $\hat m_p=s_p/n$ and
$\hat S=H/(nN)-\frac{1}{N}\sum_p\hat m_p\hat m_p^\top$.
\STATE Compute $W=\hat S^{-1/2}$ on the residual span.
\STATE For each pair, form $z_p=W(\phi_p-\hat m_p)$ in both images before the benchmark's sampling step.
\STATE Run the same cosine protocol on $\phi$ and on $z$.
\ENSURE Raw score $r$, corrected score $c$, and relative gain $(c-r)/r$ for $r>0$.
\end{algorithmic}
\end{algorithm}

The same isometry preserves linear interpolation of residuals in the fitted span whenever the resulting vectors are nonzero.
Outside that span, or with numerical eigenvalue floors, the guarantee need not hold.

\paragraph{Why this metric?}
\Cref{alg:fixed} stores $N$ means and one matrix.
Suppose a deterministic rule sees only the cell means and a positive-definite pooled residual covariance $S$, and uses one invertible $L$ for all cells.
To preserve every cosine under $\mathcal G_2$ on full-support distributions with $D\ge2$, it must center at each cell mean and satisfy $L^\top L\propto S^{-1}$ (\cref{cor:unique}).
Thus the scores are unique under these restrictions. Additional cell statistics give other choices.

\paragraph{The price of stabilization.}
Whitening gives every retained direction equal expected weight in squared distance between independent pooled residuals.
To limit amplification of small eigenvalues $\lambda_k$, we can shrink them toward their mean $\bar\lambda$.
The weights on squared coordinates become
\begin{equation}\label{eq:weights}
  w_k=1\ \ (\text{raw}),\,\,\,\, w_k=\frac{1}{(1-\alpha)\lambda_k+\alpha\bar\lambda}\ \ (\text{whiten}).
\end{equation}
At $\alpha=1$ the metric is Euclidean up to scale.
Any fixed $\alpha>0$ loses the general change-of-basis guarantee (\cref{app:posinv}).
We therefore set $\alpha=0$ for the reference comparison.

\subsection{How far can cell statistics take us?}\label{sec:boundary}

What if a predictor can also undo a change in scale at each location? The answer depends on whether the channels scale together.

\paragraph{A gain per cell ($\mathcal G_2^+$).}
Cosine discards vector length, so we might expect $\phi'_p=s_p A\phi_p+c_p$ with $s_p>0$ to be harmless.
But the factor $s_p^2$ changes how much cell $p$ contributes to the pooled covariance.
For positive-definite $\Sigma_p$, whiten the residuals with the pooled \emph{shape}
\[
 \widetilde\Sigma=\E_p\big[\Sigma_p/\det(\Sigma_p)^{1/D}\big].
\]
The factor $s_p^2$ cancels. The resulting pooled shape satisfies $\widetilde\Sigma'=|\det A|^{-2/D}A\widetilde\Sigma A^\top$.
Cell scales cancel in token cosines but can matter after interpolation (\cref{prop:shape}).

\paragraph{A basis per cell ($\mathcal G_3$).}
A predictor with independent weights could absorb $\phi'_p=A_p\phi_p+c_p$ for arbitrary invertible $A_p$.
Whitening each cell separately now leaves a different orthogonal $Q_p$ at each cell.
Cross-cell inner products retain the unknown factor $Q_p^\top Q_q$.

\begin{proposition}[Limit of per-cell statistics]\label{prop:nog3}
Let the grid have at least two cells, $D\ge2$, and let the centered tokens of every cell span $\R^D$.
Then no correction whose maps $T_p$ are computed from the per-position means and covariances, with every $L_p$ invertible, is invariant under $\mathcal G_3$.
\end{proposition}

To see the obstruction, turn one cell by $180^\circ$ about its mean in a plane of two covariance eigenvectors.
Its moments stay fixed, so the correction stays fixed.
Yet a direction that pointed toward a match can now point away from it (\cref{app:limits}).

Could we allow just a few more changes beyond $\mathcal G_2^+$ while retaining a universal guarantee?

\begin{theorem}[Boundary for cell means and covariances]\label{thm:boundary}
On a finite grid of at least two cells with $D\ge2$, no fixed group $H$ satisfying
$\mathcal G_2^+\subsetneq H\subseteq\mathcal G_3$
admits an invertible affine correction based only on cell means and covariances that preserves all cosines for every collection of full-support cell distributions with positive-definite covariances.
\end{theorem}

The proof constructs a relative flip that preserves all cell moments up to order two (\cref{prop:maximal}).
This leaves open a useful possibility. The data may reveal shared axes.

\begin{figure*}[t]
\centering
\resizebox{\linewidth}{!}{%
\begin{tikzpicture}[x=1pt,y=1pt,inner sep=0pt,outer sep=0pt,text=ReadInk,font=\rmfamily\fontsize{8.25}{9.25}\selectfont]
\path[use as bounding box] (0,0) rectangle (488,137);
\node[anchor=west,font=\rmfamily\bfseries\small] at (0,130) {Frozen features};
\fill[RawBar] (0,117.7) rectangle (7,121.5);
\node[anchor=west,text=ReadSlate,font=\rmfamily\fontsize{7.7}{8.2}\selectfont] at (10,119.5) {Raw};
\fill[PatchBlue] (30,117.7) rectangle (37,121.5);
\node[anchor=west,text=ReadSlate,font=\rmfamily\fontsize{7.7}{8.2}\selectfont] at (40,119.5) {Corrected};
\fill[ReadFog!21] (0,86) rectangle (488,110);
\draw[ReadFog,line width=.4pt] (0,112)--(488,112);
\draw[ReadFog,line width=.4pt] (0,84)--(488,84);
\draw[ReadFog,line width=.4pt] (0,15)--(488,15);
\node[anchor=west] at (2,104.00) {DINOv3 (LN on)};
\node[anchor=west] at (2,92.55) {DINOv3 (LN off)};
\node[anchor=west] at (2,77.10) {DINO};
\node[anchor=west] at (2,65.65) {iBOT};
\node[anchor=west] at (2,54.20) {MAE};
\node[anchor=west] at (2,42.75) {CLIP};
\node[anchor=west] at (2,31.30) {DINOv2};
\node[anchor=west] at (2,19.85) {DINOv2 (reg.)};
\begin{scope}[shift={(84,0)}]
\node[anchor=west,font=\rmfamily\bfseries\fontsize{9.7}{11}\selectfont] at (0,130) {ScanNet-1500};
\node[anchor=west,text=ReadSlate] at (0,119) {Median relative gain};
\node[anchor=east,text=ReadBlue,font=\rmfamily\bfseries\small] at (126,119) {+30.8\%};
\foreach \v in {0,20,40,60}{
  \draw[ReadFog,line width=.34pt] ({1.39*\v},16)--({1.39*\v},111);
  \node[text=ReadSlate,font=\rmfamily\fontsize{7.5}{8.5}\selectfont] at ({1.39*\v},9) {\v};}
\fill[RawBar] (0,104.30) rectangle (54.2656,107.76);
\fill[PatchBlue] (0,100.24) rectangle (81.5652,103.70);
\node[anchor=east,text=ReadInk] at (126,104.00) {+50.3\%};
\fill[RawBar] (0,92.85) rectangle (67.9293,96.31);
\fill[PatchBlue] (0,88.79) rectangle (81.4818,92.25);
\node[anchor=east,text=ReadInk] at (126,92.55) {+20.0\%};
\fill[RawBar] (0,77.40) rectangle (47.2183,80.86);
\fill[PatchBlue] (0,73.34) rectangle (55.6000,76.80);
\node[anchor=east,text=ReadInk] at (126,77.10) {+17.8\%};
\fill[RawBar] (0,65.95) rectangle (39.1841,69.41);
\fill[PatchBlue] (0,61.89) rectangle (51.7914,65.35);
\node[anchor=east,text=ReadInk] at (126,65.65) {+32.2\%};
\fill[RawBar] (0,54.50) rectangle (13.2328,57.96);
\fill[PatchBlue] (0,50.44) rectangle (26.1876,53.90);
\node[anchor=east,text=ReadInk] at (126,54.20) {+97.9\%};
\fill[RawBar] (0,43.05) rectangle (19.2515,46.51);
\fill[PatchBlue] (0,38.99) rectangle (28.1614,42.45);
\node[anchor=east,text=ReadInk] at (126,42.75) {+46.3\%};
\fill[RawBar] (0,31.60) rectangle (38.2667,35.06);
\fill[PatchBlue] (0,27.54) rectangle (49.4979,31.00);
\node[anchor=east,text=ReadInk] at (126,31.30) {+29.3\%};
\fill[RawBar] (0,20.15) rectangle (44.7858,23.61);
\fill[PatchBlue] (0,16.09) rectangle (55.6000,19.55);
\node[anchor=east,text=ReadInk] at (126,19.85) {+24.1\%};
\end{scope}
\begin{scope}[shift={(221,0)}]
\node[anchor=west,font=\rmfamily\bfseries\fontsize{9.7}{11}\selectfont] at (0,130) {NAVI};
\node[anchor=west,text=ReadSlate] at (0,119) {Median relative gain};
\node[anchor=east,text=ReadBlue,font=\rmfamily\bfseries\small] at (126,119) {+2.9\%};
\foreach \v in {0,20,40,60}{
  \draw[ReadFog,line width=.34pt] ({1.39*\v},16)--({1.39*\v},111);
  \node[text=ReadSlate,font=\rmfamily\fontsize{7.5}{8.5}\selectfont] at ({1.39*\v},9) {\v};}
\fill[RawBar] (0,104.30) rectangle (79.2578,107.76);
\fill[PatchBlue] (0,100.24) rectangle (85.5406,103.70);
\node[anchor=east,text=ReadInk] at (126,104.00) {+7.9\%};
\fill[RawBar] (0,92.85) rectangle (81.8849,96.31);
\fill[PatchBlue] (0,88.79) rectangle (85.6240,92.25);
\node[anchor=east,text=ReadInk] at (126,92.55) {+4.6\%};
\fill[RawBar] (0,77.40) rectangle (66.3030,80.86);
\fill[PatchBlue] (0,73.34) rectangle (67.4567,76.80);
\node[anchor=east,text=ReadInk] at (126,77.10) {+1.7\%};
\fill[RawBar] (0,65.95) rectangle (68.0822,69.41);
\fill[PatchBlue] (0,61.89) rectangle (70.1255,65.35);
\node[anchor=east,text=ReadInk] at (126,65.65) {+3.0\%};
\fill[RawBar] (0,54.50) rectangle (53.1675,57.96);
\fill[PatchBlue] (0,50.44) rectangle (54.6131,53.90);
\node[anchor=east,text=ReadInk] at (126,54.20) {+2.7\%};
\fill[RawBar] (0,43.05) rectangle (51.7775,46.51);
\fill[PatchBlue] (0,38.99) rectangle (54.8911,42.45);
\node[anchor=east,text=ReadInk] at (126,42.75) {+6.0\%};
\fill[RawBar] (0,31.60) rectangle (81.3845,35.06);
\fill[PatchBlue] (0,27.54) rectangle (82.3019,31.00);
\node[anchor=east,text=ReadInk] at (126,31.30) {+1.1\%};
\fill[RawBar] (0,20.15) rectangle (78.9798,23.61);
\fill[PatchBlue] (0,16.09) rectangle (80.6478,19.55);
\node[anchor=east,text=ReadInk] at (126,19.85) {+2.1\%};
\end{scope}
\begin{scope}[shift={(358,0)}]
\node[anchor=west,font=\rmfamily\bfseries\fontsize{9.7}{11}\selectfont] at (0,130) {SPair-71k};
\node[anchor=west,text=ReadSlate] at (0,119) {Median relative gain};
\node[anchor=east,text=ReadBlue,font=\rmfamily\bfseries\small] at (126,119) {+1.7\%};
\foreach \v in {0,20,40,60}{
  \draw[ReadFog,line width=.34pt] ({1.39*\v},16)--({1.39*\v},111);
  \node[text=ReadSlate,font=\rmfamily\fontsize{7.5}{8.5}\selectfont] at ({1.39*\v},9) {\v};}
\fill[RawBar] (0,104.30) rectangle (76.2276,107.76);
\fill[PatchBlue] (0,100.24) rectangle (78.4238,103.70);
\node[anchor=east,text=ReadInk] at (126,104.00) {+2.9\%};
\fill[RawBar] (0,92.85) rectangle (79.0632,96.31);
\fill[PatchBlue] (0,88.79) rectangle (78.3960,92.25);
\node[anchor=east,text=ReadRust] at (126,92.55) {{\small$-$}0.8\%};
\fill[RawBar] (0,77.40) rectangle (34.8612,80.86);
\fill[PatchBlue] (0,73.34) rectangle (36.6821,76.80);
\node[anchor=east,text=ReadInk] at (126,77.10) {+5.2\%};
\fill[RawBar] (0,65.95) rectangle (45.5781,69.41);
\fill[PatchBlue] (0,61.89) rectangle (45.7727,65.35);
\node[anchor=east,text=ReadInk] at (126,65.65) {+0.4\%};
\fill[RawBar] (0,54.50) rectangle (9.6466,57.96);
\fill[PatchBlue] (0,50.44) rectangle (10.9810,53.90);
\node[anchor=east,text=ReadInk] at (126,54.20) {+13.8\%};
\fill[RawBar] (0,43.05) rectangle (16.2908,46.51);
\fill[PatchBlue] (0,38.99) rectangle (20.1411,42.45);
\node[anchor=east,text=ReadInk] at (126,42.75) {+23.6\%};
\fill[RawBar] (0,31.60) rectangle (78.8269,35.06);
\fill[PatchBlue] (0,27.54) rectangle (78.9242,31.00);
\node[anchor=east,text=ReadInk] at (126,31.30) {+0.1\%};
\fill[RawBar] (0,20.15) rectangle (74.5457,23.61);
\fill[PatchBlue] (0,16.09) rectangle (74.8654,19.55);
\node[anchor=east,text=ReadInk] at (126,19.85) {+0.4\%};
\end{scope}
\fill[RawBar] (1,9.6) rectangle (10,12.6);
\fill[PatchBlue] (1,5.6) rectangle (10,8.6);
\node[anchor=west,text=ReadSlate,font=\rmfamily\fontsize{7.5}{8.5}\selectfont] at (13,9) {Score (\%)};
\end{tikzpicture}%
}
\caption{\textbf{Centering then whitening improves 23 of 24 raw scores.} Bars show scores in percent. Labels give relative changes from raw cosine (gray) to \ccw{} (blue), with medians over eight configurations.
The only drop is on SPair for DINOv3 without final LayerNorm (LN). Each readout selects its own queries on ScanNet and NAVI. Reg.\ denotes registers.}
\label{fig:benchmarks}
\end{figure*}
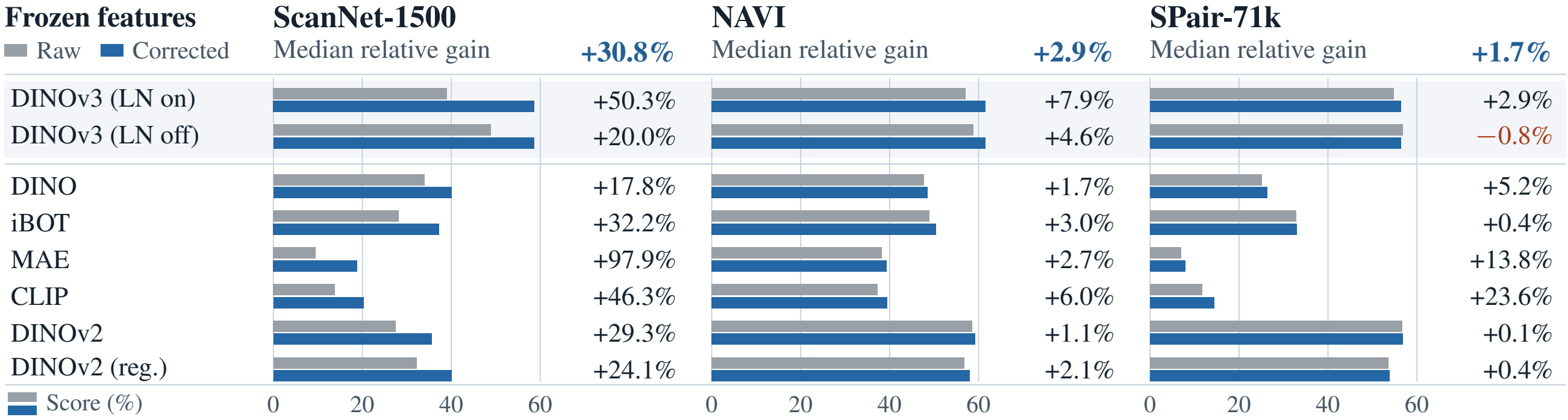

\subsection{When cells share axes but differ in scale}\label{sec:readout}

A channel may vary more near the image boundary.
To estimate these differences without losing alignment, form $\Omega_p=\Sbar^{-1/2}\Sigma_p\Sbar^{-1/2}$ on the retained span.
If the $\Omega_p$ commute and are positive definite, one orthogonal $U$ diagonalizes them all.
Dividing by local standard deviations in that basis cancels positive gains along each shared axis at each cell (\cref{prop:sharedaxes}).
The axes here depend on the data, which is why this is consistent with \cref{thm:boundary}.

In practice we seek a basis $U$ that makes the $\Omega_p$ as nearly diagonal as possible \citep{flury1984}.
The diagonal matrices $D_p=\diag(U^\top\Omega_p U)$ average to $I$.
In \emph{\ccbs{}}, we interpolate between local and pooled variances,
\begin{equation}\label{eq:cbs}
\begin{aligned}
 V_p(\eta)&=(1-\eta)D_p+\eta I,\\
 T_p(\phi)&=V_p(\eta)^{-1/2} U^\top\Sbar^{-1/2}(\phi-m_p).
\end{aligned}
\end{equation}
\begin{samepage}At $\eta=0$ each channel uses its own local standard deviation, assumed positive.
At $\eta=1$ we recover \ccw{} up to a common orthogonal map.\par\end{samepage}
Positive $\eta$ caps amplification at $1/\sqrt{\eta}$, useful when local estimates are noisy.
Here $\eta$ acts \emph{after} pooled whitening, whereas $\alpha$ changes the whitening itself.
An exact fit with a unique optimal basis up to signs and order retains $\mathcal G_2$ invariance (\cref{app:shared}).

We fit the moments and the basis on unlabeled images (\cref{app:impl}). With fixed $\eta$, the benchmark labels enter only when scoring the matches. We separately test how much selecting $\eta$ on held-out pairs adds (\cref{sec:exp-eta}).

\subsection{What information can matched pairs supply?}\label{sec:method-optimal}

Pairs relate cells directly.
Their cross-covariances can align separately whitened cells under $\mathcal G_3$ if the alignment optimum is unique up to a shared orthogonal map (\cref{prop:sync}).
We use pairs to identify directions that remain stable across views.

Model centered differences as zero-mean Gaussians with positive-definite covariances $C_W$ for matches and $C_B$ for unrelated pairs.
Up to scale and an additive constant, the negative log likelihood ratio is a quadratic form with the KISSME matrix $C_W^{-1}-C_B^{-1}$ \citep{kostinger2012}.
It reproduces $C_B$ whitening up to a positive factor exactly when $C_W=rC_B$ for $0<r<1$.
Otherwise, diagonalizing $C_W$ in the $C_B$-whitened frame gives direction-specific variances $r_k$ and weights $r_k^{-1}-1$ (\cref{app:lr}).

Our \emph{clipped difference ratio} scales the corresponding token coordinates by $\sqrt{\max(r_k^{-1}-1,0)}$ before cosine matching, falling back to $C_B$ whitening if all weights vanish.
This retains the XQDA subspace for fixed covariances \citep{liao2015xqda}. The Gaussian criterion applies before clipping and normalization.

\section{Experiments and Results}\label{sec:experiments}

We test whether rankings survive a change of readout, then isolate the role of displacement and ask what local statistics and paired views add.

\begin{table*}[t]
\caption{\textbf{The readout can reverse the order of DINOv3 and DINOv2.} Scores in percent. Bold marks each row's best fixed score.
After centering at each cell, we either stop, divide each channel by its standard deviation at that cell, or whiten with the unshrunk pooled residual covariance.
The right block uses labels from the opposite fold to tune each readout (only $\eta$ for common-basis standardization).
LN denotes final LayerNorm and reg.\ denotes registers.}
\label{tab:main}
\centering\small
\setlength{\tabcolsep}{2.8pt}
\begin{tabular*}{\textwidth}{@{\extracolsep{\fill}}lrrrr@{\hspace{1.35em}}rrrr@{}}
\toprule
& \multicolumn{4}{c}{\scorehead{Fixed, no benchmark tuning}} & \multicolumn{4}{c}{\textbf{Tuned with benchmark labels}} \\
\cmidrule(lr){2-5}\cmidrule(lr){6-9}
Features & \shortstack[r]{Raw\\cosine} & \shortstack[r]{Center\\only} & \shortstack[r]{Standardize\\per cell} & \shortstack[r]{Center Then\\Whiten} & \shortstack[r]{Global\\whitening} & \shortstack[r]{Common-basis\\standardization} & \shortstack[r]{Clipped\\difference ratio} & INSID3 \\
\midrule
\multicolumn{9}{@{}l}{\scorehead{ScanNet-1500}\enspace(R@10px)} \\
DINOv3 (LN on) & 39.04 & 58.20 & \textbf{59.26} & 58.68 & 58.17 & 59.19 & 59.74 & 57.60 \\
DINOv3 (LN off) & 48.87 & 57.23 & \textbf{59.53} & 58.62 & 57.92 & 59.05 & 59.69 & 56.20 \\
DINO & 33.97 & 37.64 & 37.76 & \textbf{40.00} & 39.18 & 41.06 & 40.46 & 37.58 \\
iBOT & 28.19 & 32.90 & 33.07 & \textbf{37.26} & 36.67 & 38.40 & 38.09 & 31.86 \\
MAE & 9.52 & \textbf{24.80} & 22.81 & 18.84 & 16.00 & 19.65 & 26.01 & 21.24 \\
CLIP & 13.85 & 12.78 & 17.06 & \textbf{20.26} & 20.12 & 20.69 & 20.56 & 17.95 \\
DINOv2 & 27.53 & 31.59 & 31.68 & \textbf{35.61} & 34.47 & 36.39 & 37.84 & 31.29 \\
DINOv2 (reg.) & 32.22 & 34.95 & 36.27 & \textbf{40.00} & 39.07 & 40.57 & 41.74 & 35.00 \\
\midrule
\multicolumn{9}{@{}l}{\scorehead{NAVI}\enspace(mean recall)} \\
DINOv3 (LN on) & 57.02 & 60.57 & 60.92 & \textbf{61.54} & 61.66 & 61.59 & 61.83 & 60.58 \\
DINOv3 (LN off) & 58.91 & 60.52 & 61.11 & \textbf{61.60} & 61.58 & 61.62 & 61.86 & 60.08 \\
DINO & 47.70 & 48.02 & 48.01 & \textbf{48.53} & 48.86 & 48.52 & 48.99 & 48.31 \\
iBOT & 48.98 & 49.54 & 49.48 & \textbf{50.45} & 50.56 & 50.44 & 50.92 & 49.31 \\
MAE & 38.25 & 36.63 & 37.70 & \textbf{39.29} & 39.83 & 39.29 & 40.41 & 38.46 \\
CLIP & 37.25 & 37.60 & 39.08 & \textbf{39.49} & 39.56 & 39.69 & 39.98 & 38.77 \\
DINOv2 & 58.55 & 58.97 & \textbf{59.30} & 59.21 & 59.22 & 59.22 & 59.41 & 58.69 \\
DINOv2 (reg.) & 56.82 & 57.45 & \textbf{58.58} & 58.02 & 57.97 & 58.02 & 58.20 & 57.11 \\
\midrule
\multicolumn{9}{@{}l}{\scorehead{SPair-71k}\enspace(PCK@0.1)} \\
DINOv3 (LN on) & 54.84 & 60.37 & \textbf{60.53} & 56.42 & 60.40 & 56.41 & 58.05 & 59.71 \\
DINOv3 (LN off) & 56.88 & 59.50 & \textbf{60.60} & 56.40 & 59.49 & 56.39 & 58.07 & 58.49 \\
DINO & 25.08 & \textbf{27.01} & 26.86 & 26.39 & 27.15 & 26.39 & 26.92 & 26.57 \\
iBOT & 32.79 & \textbf{34.65} & 34.61 & 32.93 & 34.53 & 32.93 & 33.97 & 33.70 \\
MAE & 6.94 & 7.65 & 7.81 & \textbf{7.90} & 8.78 & 7.90 & 8.12 & 7.48 \\
CLIP & 11.72 & 13.31 & 14.23 & \textbf{14.49} & 15.09 & 14.45 & 15.24 & 14.44 \\
DINOv2 & 56.71 & 57.76 & \textbf{58.31} & 56.78 & 57.99 & 56.81 & 57.46 & 57.20 \\
DINOv2 (reg.) & 53.63 & 54.81 & \textbf{56.94} & 53.86 & 55.23 & 53.85 & 54.93 & 54.22 \\
\bottomrule
\end{tabular*}
\end{table*}

\subsection{Experimental setup}\label{sec:setup}

\paragraph{Paired comparisons.}
We fix features, pairs and the cosine matcher within each row of \cref{tab:main}.
We evaluate ViT-B/16 checkpoints of DINOv3, DINO, iBOT, MAE and LAION-CLIP \citep{simeoni2025dinov3,caron2021dino,zhou2022ibot,he2022mae,radford2021clip,cherti2023openclip} and ViT-B/14 checkpoints of DINOv2 with and without registers \citep{oquab2024dinov2,darcet2024registers}.
Unless marked, DINOv2 denotes the checkpoint without registers.
Two DINOv3 exports give eight configurations.
NAVI and SPair use the official DINOv3 implementation for both exports. ScanNet uses timm with LayerNorm and the official code without it (\cref{app:impl}).

\paragraph{Correspondence tasks.}
ScanNet-1500 measures scene recall within ten pixels on the quarter-resolution grid over $1{,}500$ pairs \citep{dai2017scannet,elbanani2024probe3d}.
NAVI measures object recall averaged over 1, 2 and 5\,cm on $5{,}375$ pairs \citep{jampani2023navi}.
Each readout keeps its own $1{,}000$ most confident matches per pair, so recall reflects selection and localization.
SPair-71k instead tests semantic parts across instances on $12{,}234$ pairs \citep{min2019spair}.
Its class-averaged percentage of correct keypoints (PCK) uses a tolerance of $10\%$ of the target box's longer side.

\paragraph{Calibration and selection.}
For \cref{tab:main}, we fit cell means, whitening statistics and shared axes on $1{,}000$ unlabeled COCO val2017 images resized to the evaluation grid \citep{lin2014coco}.
The difference ratio uses $C_B=2\Sbar$ and estimates $C_W$ from two perspective warps of each image.
INSID3 uses synthetic inputs \citep{insid3}.

For each tuned column we select parameters on even-indexed pairs and score on odd pairs, then swap folds and average.
SPair splits within class, and images may recur across folds.
We select shrinkage for global whitening and the difference ratio, $\eta$ for \ccbs{}, and the recipe and rank for INSID3 (\cref{app:impl}).

\subsection{Does the choice of encoder change?}\label{sec:exp-main}

\begin{figure*}[t]
\centering
\resizebox{\linewidth}{!}{%
\begin{tikzpicture}[x=1pt,y=1pt,font=\rmfamily\fontsize{8.8}{10}\selectfont,text=ReadInk,inner sep=0pt,outer sep=0pt]
\path[use as bounding box] (0,0) rectangle (488,119);
\fill[ReadFog!21] (0,2) rectangle (488,20);
\draw[ReadFog,line width=.4pt] (0,93)--(488,93);
\draw[ReadFog,line width=.45pt] (0,56.5)--(488,56.5);
\draw[ReadFog,line width=.4pt] (0,2)--(488,2);
\node[anchor=west,font=\rmfamily\bfseries\small] at (0,112) {DINOv3 export};
\fill[PatchOrange] (3.4,100.8) circle (2.55pt);
\node[anchor=west,text=ReadSlate] at (10.4,100.8) {LN on};
\fill[PatchBlue,shift={(47,100.8)}] (0,3.2)--(3.2,0)--(0,-3.2)--(-3.2,0)--cycle;
\node[anchor=west,text=ReadSlate] at (54,100.8) {LN off};
\node[anchor=west] at (0,83) {Raw cosine};
\node[anchor=west] at (0,66) {Global centering};
\node[anchor=west] at (0,47) {Cell centering};
\node[anchor=west] at (0,29.3) {Standardize per cell};
\node[anchor=west] at (0,11) {\textbf{Center Then Whiten}};
\node[font=\rmfamily\bfseries\fontsize{10}{11}\selectfont] at (184,112) {NAVI};
\node[text=ReadSlate] at (137,100.8) {DINOv2 leads};
\node[text=ReadSlate] at (231,100.8) {DINOv3 leads};
\node[text=ReadSlate] at (184,100.8) {$0$};
\draw[ReadFog!65,line width=.3pt,dash pattern=on 1pt off 1.65pt] (134,2)--(134,93);
\draw[ReadFog!65,line width=.3pt,dash pattern=on 1pt off 1.65pt] (159,2)--(159,93);
\draw[ReadFog!65,line width=.3pt,dash pattern=on 1pt off 1.65pt] (209,2)--(209,93);
\draw[ReadFog!65,line width=.3pt,dash pattern=on 1pt off 1.65pt] (234,2)--(234,93);
\draw[ReadSlate,line width=.62pt] (184,2)--(184,93);
\draw[ReadSlate!68,line width=1.1pt] (145.75,83)--(193.0,83);
\fill[PatchOrange] (145.75,83) circle (2.5pt);
\fill[PatchBlue,shift={(193.0,83)}] (0,3.2)--(3.2,0)--(0,-3.2)--(-3.2,0)--cycle;
\node[anchor=east,text=ReadRust,fill=white,fill opacity=.85,text opacity=1,inner sep=.45pt] at (140.75,83.00) {$-$1.53};
\node[anchor=west,text=ReadBlue,fill=white,fill opacity=.85,text opacity=1,inner sep=.45pt] at (198.00,83.00) {+0.36};
\draw[ReadSlate!68,line width=1.1pt] (153.75,66)--(219.75,66);
\fill[PatchOrange] (153.75,66) circle (2.5pt);
\fill[PatchBlue,shift={(219.75,66)}] (0,3.2)--(3.2,0)--(0,-3.2)--(-3.2,0)--cycle;
\node[anchor=east,text=ReadRust,fill=white,fill opacity=.85,text opacity=1,inner sep=.45pt] at (148.75,66.00) {$-$1.21};
\node[anchor=west,text=ReadBlue,fill=white,fill opacity=.85,text opacity=1,inner sep=.45pt] at (224.75,66.00) {+1.43};
\draw[ReadSlate!68,line width=1.1pt] (224.0,49.65)--(222.75,44.35);
\fill[PatchOrange] (224.0,49.65) circle (2.5pt);
\fill[PatchBlue,shift={(222.75,44.35)}] (0,3.2)--(3.2,0)--(0,-3.2)--(-3.2,0)--cycle;
\node[anchor=west,text=ReadRust,fill=white,fill opacity=.85,text opacity=1,inner sep=.45pt] at (229.00,49.65) {+1.60};
\node[anchor=east,text=ReadBlue,fill=white,fill opacity=.85,text opacity=1,inner sep=.45pt] at (217.75,44.35) {+1.55};
\draw[ReadSlate!68,line width=1.1pt] (224.5,31.95)--(229.25,26.650000000000002);
\fill[PatchOrange] (224.5,31.95) circle (2.5pt);
\fill[PatchBlue,shift={(229.25,26.650000000000002)}] (0,3.2)--(3.2,0)--(0,-3.2)--(-3.2,0)--cycle;
\node[anchor=east,text=ReadRust,fill=white,fill opacity=.85,text opacity=1,inner sep=.45pt] at (219.50,31.95) {+1.62};
\node[anchor=west,text=ReadBlue,fill=white,fill opacity=.85,text opacity=1,inner sep=.45pt] at (234.25,26.65) {+1.81};
\draw[ReadSlate!68,line width=1.1pt] (242.25,13.65)--(243.75,8.35);
\fill[PatchOrange] (242.25,13.65) circle (2.5pt);
\fill[PatchBlue,shift={(243.75,8.35)}] (0,3.2)--(3.2,0)--(0,-3.2)--(-3.2,0)--cycle;
\node[anchor=east,text=ReadRust,fill=white,fill opacity=.85,text opacity=1,inner sep=.45pt] at (237.25,13.65) {+2.33};
\node[anchor=west,text=ReadBlue,fill=white,fill opacity=.85,text opacity=1,inner sep=.45pt] at (248.75,8.35) {+2.39};
\node[font=\rmfamily\bfseries\fontsize{10}{11}\selectfont] at (388,112) {SPair-71k};
\node[text=ReadSlate] at (341,100.8) {DINOv2 leads};
\node[text=ReadSlate] at (435,100.8) {DINOv3 leads};
\node[text=ReadSlate] at (388,100.8) {$0$};
\draw[ReadFog!65,line width=.3pt,dash pattern=on 1pt off 1.65pt] (338,2)--(338,93);
\draw[ReadFog!65,line width=.3pt,dash pattern=on 1pt off 1.65pt] (363,2)--(363,93);
\draw[ReadFog!65,line width=.3pt,dash pattern=on 1pt off 1.65pt] (413,2)--(413,93);
\draw[ReadFog!65,line width=.3pt,dash pattern=on 1pt off 1.65pt] (438,2)--(438,93);
\draw[ReadSlate,line width=.62pt] (388,2)--(388,93);
\draw[ReadSlate!68,line width=1.1pt] (341.25,83)--(392.25,83);
\fill[PatchOrange] (341.25,83) circle (2.5pt);
\fill[PatchBlue,shift={(392.25,83)}] (0,3.2)--(3.2,0)--(0,-3.2)--(-3.2,0)--cycle;
\node[anchor=east,text=ReadRust,fill=white,fill opacity=.85,text opacity=1,inner sep=.45pt] at (336.25,83.00) {$-$1.87};
\node[anchor=west,text=ReadBlue,fill=white,fill opacity=.85,text opacity=1,inner sep=.45pt] at (397.25,83.00) {+0.17};
\draw[ReadSlate!68,line width=1.1pt] (331.25,66)--(418.5,66);
\fill[PatchOrange] (331.25,66) circle (2.5pt);
\fill[PatchBlue,shift={(418.5,66)}] (0,3.2)--(3.2,0)--(0,-3.2)--(-3.2,0)--cycle;
\node[anchor=east,text=ReadRust,fill=white,fill opacity=.85,text opacity=1,inner sep=.45pt] at (326.25,66.00) {$-$2.27};
\node[anchor=west,text=ReadBlue,fill=white,fill opacity=.85,text opacity=1,inner sep=.45pt] at (423.50,66.00) {+1.22};
\draw[ReadSlate!68,line width=1.1pt] (453.25,47)--(431.5,47);
\fill[PatchOrange] (453.25,47) circle (2.5pt);
\fill[PatchBlue,shift={(431.5,47)}] (0,3.2)--(3.2,0)--(0,-3.2)--(-3.2,0)--cycle;
\node[anchor=west,text=ReadRust,fill=white,fill opacity=.85,text opacity=1,inner sep=.45pt] at (458.25,47.00) {+2.61};
\node[anchor=east,text=ReadBlue,fill=white,fill opacity=.85,text opacity=1,inner sep=.45pt] at (426.50,47.00) {+1.74};
\draw[ReadSlate!68,line width=1.1pt] (443.5,31.95)--(445.25,26.650000000000002);
\fill[PatchOrange] (443.5,31.95) circle (2.5pt);
\fill[PatchBlue,shift={(445.25,26.650000000000002)}] (0,3.2)--(3.2,0)--(0,-3.2)--(-3.2,0)--cycle;
\node[anchor=east,text=ReadRust,fill=white,fill opacity=.85,text opacity=1,inner sep=.45pt] at (438.50,31.95) {+2.22};
\node[anchor=west,text=ReadBlue,fill=white,fill opacity=.85,text opacity=1,inner sep=.45pt] at (450.25,26.65) {+2.29};
\draw[ReadSlate!68,line width=1.1pt] (379.0,15.4)--(378.5,6.6);
\fill[PatchOrange] (379.0,15.4) circle (2.5pt);
\fill[PatchBlue,shift={(378.5,6.6)}] (0,3.2)--(3.2,0)--(0,-3.2)--(-3.2,0)--cycle;
\node[anchor=east,text=ReadRust,fill=white,fill opacity=.85,text opacity=1,inner sep=.45pt] at (374.00,15.40) {$-$0.36};
\node[anchor=east,text=ReadBlue,fill=white,fill opacity=.85,text opacity=1,inner sep=.45pt] at (373.50,6.60) {$-$0.38};
\end{tikzpicture}}
\caption{\textbf{Per-cell centering removes both ranking reversals. Global centering leaves both intact.}
Dots show DINOv3 minus DINOv2 (without registers) in percentage points. A line crosses zero if applying final LayerNorm (LN) to DINOv3 changes which encoder leads. All five readouts are fixed without benchmark labels (\cref{tab:main,app:main-full}).}
\label{fig:margin-rank}
\end{figure*}
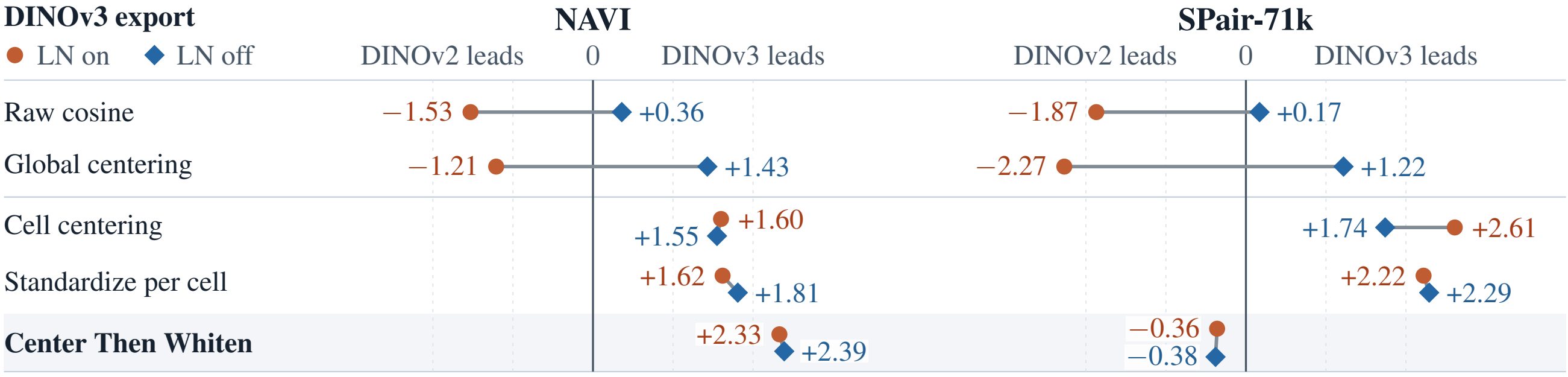

Does subtracting a single mean suffice?
With raw cosine, DINOv3 leads DINOv2 without registers on both NAVI and SPair before final LayerNorm and trails it afterward.
Global centering preserves both reversals. Per-cell centering puts DINOv3 ahead in all four cases (\cref{fig:margin-rank}).
Whitening then widens the lead on NAVI and reverses it on SPair.

\paragraph{Can two stable comparisons disagree?}
On SPair, channel standardization at each cell puts DINOv3 more than two points ahead. \ccw{} puts it less than half a point behind.
The gaps between the two DINOv3 exports are only $0.07$ and $0.02$ points, respectively.
Changing the feature axes can alter the standardized scores. Refitting \ccw{} preserves angles on the fitted span.

\paragraph{How often does the order change?}
Switching from raw cosine to \ccw{} reverses five of $84$ pairwise comparisons between feature configurations (\cref{tab:main}). Two compare DINOv3 exports, two compare DINOv3 with DINOv2 and one compares MAE with CLIP. DINO and DINOv2 with registers tie at $40.00$ on ScanNet at the displayed precision.

\paragraph{What does whitening add?}
Cell centering beats raw cosine in $22$ of $24$ cases and global centering in $14$ (\cref{app:main-full}).
Whitening improves on centering in seven of eight cases on ScanNet, eight on NAVI and two on SPair. It beats per-cell standardization in $13$ of $24$ cases.

\begin{samepage}On ScanNet, DINOv3 with LayerNorm scores $39.04$ raw, $39.52$ after global centering and $58.20$ after cell centering. Whitening adds $0.48$ points. On SPair it costs $3.95$.\par\end{samepage}

\begin{samepage}Low baselines amplify the relative gains in \cref{fig:benchmarks}. MAE's $+97.9\%$ on ScanNet takes recall from $9.52$ to $18.84$.
Tuned global whitening beats \ccw{} in all eight SPair comparisons, six on NAVI and none on ScanNet. This changes the mean, covariance and access to labels together (\cref{app:impl}).\par\end{samepage}

\subsection{Does position explain the gain?}\label{sec:exp-mech}

For DINOv3 with LayerNorm, cell means explain $22\%$ of token variance on the ScanNet grid.
Of its confident errors, $31.8\%$ fall within ten pixels of the query location, versus $1.4\%$ for uniform valid candidates.
Nearby content might explain this pattern. To hold scene geometry fixed, we match two crops of each of $200$ COCO images excluded from calibration. We shift horizontally, search the full grid and average both shift directions within each image.

\begin{figure}[!ht]
\centering
\resizebox{\columnwidth}{!}{%
\begin{tikzpicture}[x=1pt,y=1pt,inner sep=0pt,outer sep=0pt,text=ReadInk,font=\rmfamily\fontsize{8.25}{9.25}\selectfont]
\path[use as bounding box] (0,0) rectangle (238,114);
\node[font=\rmfamily\bfseries\small] at (40,108) {(a) Shift the crop};
\node[font=\rmfamily\bfseries\small] at (162,108) {(b) Centering vs. raw cosine};
\draw[ReadFog,line width=.42pt] (82,0)--(82,114);
\node at (39,93) {Query crop};
\begin{scope}[shift={(13,56)},scale=1.28]
\patchgrid{0}{0}\querymark{12}{12}
\end{scope}
\begin{scope}[shift={(13,11)},scale=1.28]
\patchgrid{0}{0}\wrongmark{12}{12}\truemark{28}{12}
\end{scope}
\draw[ReadRule,densely dashed,line width=.58pt] (28.36,67.1)--(28.36,31);
\draw[ReadInk,->,>=stealth,line width=.66pt] (28.36,48)--(48.84,48);
\draw[ReadRule,densely dashed,line width=.58pt] (48.84,46)--(48.84,31);
\node[anchor=west] at (53,48) {\textit{d}};
\node at (39,3) {Target crop};
\node at (162,93) {Exact recall gain at 16 patches};
\foreach \t in {0,5,10,15,20}{
  \draw[ReadFog,line width=.38pt] ({122+5.1*\t},24)--({122+5.1*\t},83);
  \node[text=ReadSlate] at ({122+5.1*\t},16) {\t};}
\draw[ReadInk,line width=.6pt] (122,24)--(122,83);
\node at (173,3) {Percentage points};
\foreach \y/\ln/\v/\err in {67/on/19.4/1.1,35/off/-0.5/0.6}{
  \node[anchor=east] at (109,\y) {LN \ln};
  \draw[PatchOrange!76,line width=2.15pt] (122,\y)--({122+5.1*\v},\y);
  \draw[ReadInk,line width=.72pt] ({122+5.1*(\v-\err)},\y)--({122+5.1*(\v+\err)},\y);
  \foreach \s in {-1,1}{\draw[ReadInk,line width=.72pt] ({122+5.1*(\v+\s*\err)},{\y-2.25})--++(0,4.5);}
  \fill[PatchOrange] ({122+5.1*\v},\y) circle (2.18pt);}
\node[anchor=east,fill=white,inner sep=1pt,font=\rmfamily\bfseries\small] at (231,78) {+19.4 $\pm$ 1.1};
\node[anchor=west,fill=white,inner sep=1pt,font=\rmfamily\bfseries\small] at (130,35) {$-$0.5 $\pm$ 0.6};
\end{tikzpicture}%
}%
\caption{\textbf{At 16 patches, centering helps DINOv3 only with final LayerNorm (LN).} (a) A shift of $d$ patches separates the true match (diamond) from the original location (cross). (b) Exact recall after centering minus raw cosine recall in points. Whiskers show one paired standard error over 200 COCO images after averaging opposite shifts.}
\label{fig:displace}
\end{figure}
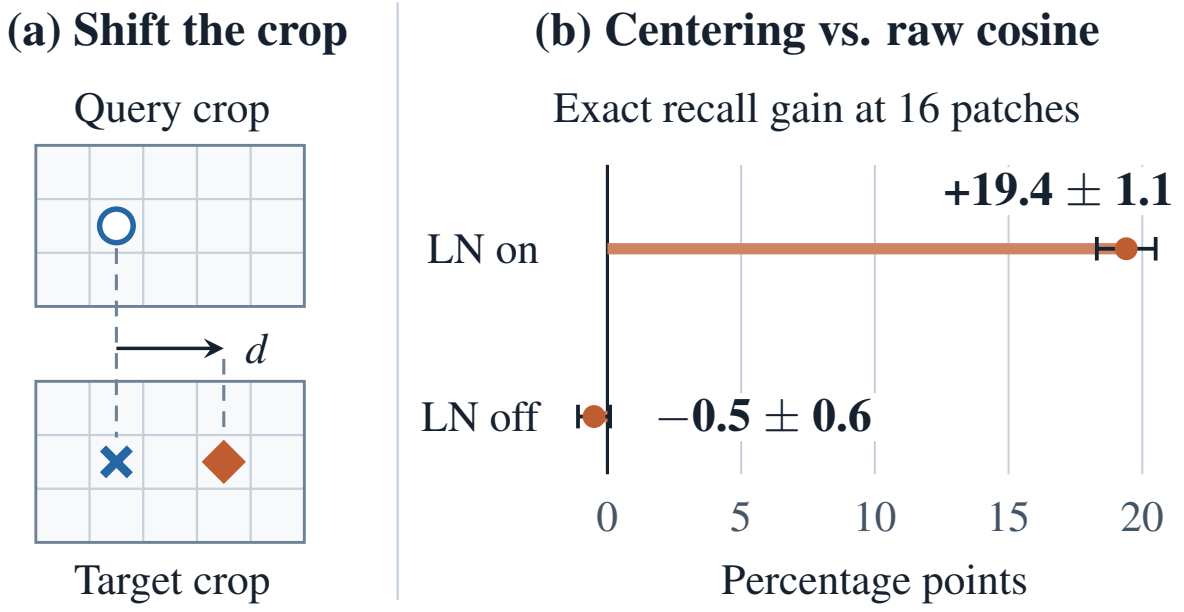

\paragraph{Displacing a known match.}
As the shift grows, the same pixels move between cells with increasingly different offsets.
We predicted larger gains at larger shifts (\cref{eq:margin}).
This holds only with LayerNorm. The gain rises from zero at one patch to $19.4$ points at sixteen. Without LayerNorm, the gain at sixteen is $-0.5$ points (\cref{fig:displace}).
At most $0.27\%$ of raw predictions hit the query cell, too few to explain the gain.

At four pixels the original cell is nearest to the true match. With LayerNorm, centering then reduces recall from $82.8\%$ to $82.1\%$.

\paragraph{When the task needs position.}\label{sec:exp-pose}
Absolute position may help predict depth.
On NYUv2 \citep{silberman2012nyu}, we fit a shared affine probe to log depth with $32$ tokens from each of $512$ training images.
We use DINOv3 with LayerNorm and a $30\times40$ grid.
Across $654$ test images, \ccw{} raises mean depth RMSE by $19.58$\,mm over raw features. Supplying the cell mean separately reduces that penalty to $0.88$\,mm (\cref{app:impl}).
The same offset can interfere with matching and carry useful depth information.

\begin{figure*}[t]
\centering
\resizebox{\linewidth}{!}{%
\begin{tikzpicture}[x=1pt,y=1pt,font=\rmfamily\fontsize{8.15}{9.2}\selectfont,text=ReadInk,inner sep=0pt,outer sep=0pt]
\path[use as bounding box] (0,0) rectangle (488,139);
\node[anchor=west,font=\rmfamily\bfseries\small] at (0,133) {Benchmark};
\node[anchor=west,font=\rmfamily\bfseries\small] at (51,133) {Frozen features};
\node[anchor=west,text=ReadSlate] at (0,121) {Score differences in points};
\fill[ReadFog!21] (0,91.0) rectangle (488,113);
\draw[ReadFog,line width=.45pt] (0,115)--(488,115);
\draw[ReadFog,line width=.45pt] (0,57)--(488,57);
\draw[ReadFog,line width=.45pt] (0,31)--(488,31);
\node[anchor=west,font=\rmfamily\bfseries\footnotesize] at (0,107) {ScanNet};
\node[anchor=west] at (51,107) {DINOv3 (LN on)};
\node[anchor=west] at (51,96.5) {DINOv3 (LN off)};
\node[anchor=west] at (51,86) {DINOv2};
\node[anchor=west] at (51,75.5) {CLIP};
\node[anchor=west] at (51,65) {MAE};
\node[anchor=west,font=\rmfamily\bfseries\footnotesize] at (0,49) {NAVI};
\node[anchor=west] at (51,49) {DINOv3 (LN on)};
\node[anchor=west] at (51,38.5) {DINOv3 (LN off)};
\node[anchor=west,font=\rmfamily\bfseries\footnotesize] at (0,23) {SPair-71k};
\node[anchor=west] at (51,23) {DINOv3 (LN on)};
\node[anchor=west] at (51,12.5) {DINOv3 (LN off)};
\node[font=\rmfamily\bfseries\small] at (188,133) {(a) Local vs. raw cosine};
\node[text=ReadBlue] at (188,121) {8 of 9 higher};
\draw[ReadInk!80,line width=.65pt] (140.000,7)--(140.000,113);
\node[font=\rmfamily\fontsize{7.1}{8}\selectfont,text=ReadSlate] at (140.000,1) {0};
\draw[ReadFog,line width=.34pt] (158.150,7)--(158.150,113);
\node[font=\rmfamily\fontsize{7.1}{8}\selectfont,text=ReadSlate] at (158.150,1) {5};
\draw[ReadFog,line width=.34pt] (176.300,7)--(176.300,113);
\node[font=\rmfamily\fontsize{7.1}{8}\selectfont,text=ReadSlate] at (176.300,1) {10};
\draw[ReadFog,line width=.34pt] (194.450,7)--(194.450,113);
\node[font=\rmfamily\fontsize{7.1}{8}\selectfont,text=ReadSlate] at (194.450,1) {15};
\draw[ReadFog,line width=.34pt] (212.600,7)--(212.600,113);
\node[font=\rmfamily\fontsize{7.1}{8}\selectfont,text=ReadSlate] at (212.600,1) {20};
\draw[PatchBlue!73,line width=1.28pt] (140,107)--(209.8412,107);
\fill[PatchBlue] (209.8412,107) circle (2.18pt);
\node[anchor=east,text=PatchBlue] at (245,107) {+19.24};
\draw[PatchBlue!73,line width=1.28pt] (140,96.5)--(173.7590,96.5);
\fill[PatchBlue] (173.7590,96.5) circle (2.18pt);
\node[anchor=east,text=PatchBlue] at (245,96.5) {+9.30};
\draw[PatchBlue!73,line width=1.28pt] (140,86)--(169.7297,86);
\fill[PatchBlue] (169.7297,86) circle (2.18pt);
\node[anchor=east,text=PatchBlue] at (245,86) {+8.19};
\draw[PatchBlue!73,line width=1.28pt] (140,75.5)--(164.8655,75.5);
\fill[PatchBlue] (164.8655,75.5) circle (2.18pt);
\node[anchor=east,text=PatchBlue] at (245,75.5) {+6.85};
\draw[PatchBlue!73,line width=1.28pt] (140,65)--(177.2801,65);
\fill[PatchBlue] (177.2801,65) circle (2.18pt);
\node[anchor=east,text=PatchBlue] at (245,65) {+10.27};
\draw[PatchBlue!73,line width=1.28pt] (140,49)--(155.3549,49);
\fill[PatchBlue] (155.3549,49) circle (2.18pt);
\node[anchor=east,text=PatchBlue] at (245,49) {+4.23};
\draw[PatchBlue!73,line width=1.28pt] (140,38.5)--(148.7483,38.5);
\fill[PatchBlue] (148.7483,38.5) circle (2.18pt);
\node[anchor=east,text=PatchBlue] at (245,38.5) {+2.41};
\draw[PatchBlue!73,line width=1.28pt] (140,23)--(140.1452,23);
\fill[PatchBlue] (140.1452,23) circle (2.18pt);
\node[anchor=east,text=PatchBlue] at (245,23) {+0.04};
\draw[ReadRust!73,line width=1.28pt] (140,12.5)--(132.7763,12.5);
\fill[ReadRust] (132.7763,12.5) circle (2.18pt);
\node[anchor=east,text=ReadRust] at (245,12.5) {{\small$-$}1.99};
\node[font=\rmfamily\bfseries\small] at (309,133) {(b) Local vs. pooled};
\node[text=ReadBlue] at (309,121) {3 of 9 higher};
\draw[ReadFog,line width=.34pt] (259.300,7)--(259.300,113);
\node[font=\rmfamily\fontsize{7.1}{8}\selectfont,text=ReadSlate] at (259.300,1) {{\small$-$}1.5};
\draw[ReadInk!80,line width=.65pt] (295.000,7)--(295.000,113);
\node[font=\rmfamily\fontsize{7.1}{8}\selectfont,text=ReadSlate] at (295.000,1) {0};
\draw[ReadFog,line width=.34pt] (330.700,7)--(330.700,113);
\node[font=\rmfamily\fontsize{7.1}{8}\selectfont,text=ReadSlate] at (330.700,1) {1.5};
\draw[ReadRust!73,line width=1.28pt] (295,107)--(286.4320,107);
\fill[ReadRust] (286.4320,107) circle (2.18pt);
\node[anchor=east,text=ReadRust] at (366,107) {{\small$-$}0.36};
\draw[ReadRust!73,line width=1.28pt] (295,96.5)--(287.1460,96.5);
\fill[ReadRust] (287.1460,96.5) circle (2.18pt);
\node[anchor=east,text=ReadRust] at (366,96.5) {{\small$-$}0.33};
\draw[PatchBlue!73,line width=1.28pt] (295,86)--(298.8080,86);
\fill[PatchBlue] (298.8080,86) circle (2.18pt);
\node[anchor=east,text=PatchBlue] at (366,86) {+0.16};
\draw[PatchBlue!73,line width=1.28pt] (295,75.5)--(307.3760,75.5);
\fill[PatchBlue] (307.3760,75.5) circle (2.18pt);
\node[anchor=east,text=PatchBlue] at (366,75.5) {+0.52};
\draw[PatchBlue!73,line width=1.28pt] (295,65)--(316.8960,65);
\fill[PatchBlue] (316.8960,65) circle (2.18pt);
\node[anchor=east,text=PatchBlue] at (366,65) {+0.92};
\draw[ReadRust!73,line width=1.28pt] (295,49)--(288.8120,49);
\fill[ReadRust] (288.8120,49) circle (2.18pt);
\node[anchor=east,text=ReadRust] at (366,49) {{\small$-$}0.26};
\draw[ReadRust!73,line width=1.28pt] (295,38.5)--(289.5260,38.5);
\fill[ReadRust] (289.5260,38.5) circle (2.18pt);
\node[anchor=east,text=ReadRust] at (366,38.5) {{\small$-$}0.23};
\draw[ReadRust!73,line width=1.28pt] (295,23)--(257.1580,23);
\fill[ReadRust] (257.1580,23) circle (2.18pt);
\node[anchor=east,text=ReadRust] at (366,23) {{\small$-$}1.59};
\draw[ReadRust!73,line width=1.28pt] (295,12.5)--(257.6340,12.5);
\fill[ReadRust] (257.6340,12.5) circle (2.18pt);
\node[anchor=east,text=ReadRust] at (366,12.5) {{\small$-$}1.57};
\node[font=\rmfamily\bfseries\small] at (430,133) {(c) Tuned vs. local};
\node[text=ReadBlue] at (430,121) {7 higher, 1 tie, 1 lower};
\draw[ReadFog,line width=.34pt] (380.300,7)--(380.300,113);
\node[font=\rmfamily\fontsize{7.1}{8}\selectfont,text=ReadSlate] at (380.300,1) {{\small$-$}1.5};
\draw[ReadInk!80,line width=.65pt] (416.000,7)--(416.000,113);
\node[font=\rmfamily\fontsize{7.1}{8}\selectfont,text=ReadSlate] at (416.000,1) {0};
\draw[ReadFog,line width=.34pt] (451.700,7)--(451.700,113);
\node[font=\rmfamily\fontsize{7.1}{8}\selectfont,text=ReadSlate] at (451.700,1) {1.5};
\draw[PatchBlue!73,line width=1.28pt] (416,107)--(435.7540,107);
\fill[PatchBlue] (435.7540,107) circle (2.18pt);
\node[anchor=east,text=PatchBlue] at (487,107) {+0.83};
\draw[PatchBlue!73,line width=1.28pt] (416,96.5)--(434.5640,96.5);
\fill[PatchBlue] (434.5640,96.5) circle (2.18pt);
\node[anchor=east,text=PatchBlue] at (487,96.5) {+0.78};
\draw[PatchBlue!73,line width=1.28pt] (416,86)--(431.9460,86);
\fill[PatchBlue] (431.9460,86) circle (2.18pt);
\node[anchor=east,text=PatchBlue] at (487,86) {+0.67};
\draw[ReadInk!73,line width=1.28pt] (416,75.5)--(416.0000,75.5);
\fill[ReadInk] (416.0000,75.5) circle (2.18pt);
\node[anchor=east,text=ReadInk] at (487,75.5) {0.00};
\draw[ReadRust!73,line width=1.28pt] (416,65)--(415.7620,65);
\fill[ReadRust] (415.7620,65) circle (2.18pt);
\node[anchor=east,text=ReadRust] at (487,65) {{\small$-$}0.01};
\draw[PatchBlue!73,line width=1.28pt] (416,49)--(422.9020,49);
\fill[PatchBlue] (422.9020,49) circle (2.18pt);
\node[anchor=east,text=PatchBlue] at (487,49) {+0.29};
\draw[PatchBlue!73,line width=1.28pt] (416,38.5)--(422.1880,38.5);
\fill[PatchBlue] (422.1880,38.5) circle (2.18pt);
\node[anchor=east,text=PatchBlue] at (487,38.5) {+0.26};
\draw[PatchBlue!73,line width=1.28pt] (416,23)--(453.8420,23);
\fill[PatchBlue] (453.8420,23) circle (2.18pt);
\node[anchor=east,text=PatchBlue] at (487,23) {+1.59};
\draw[PatchBlue!73,line width=1.28pt] (416,12.5)--(453.3660,12.5);
\fill[PatchBlue] (453.3660,12.5) circle (2.18pt);
\node[anchor=east,text=PatchBlue] at (487,12.5) {+1.57};
\end{tikzpicture}}
\caption{\textbf{Fixed local scaling beats raw cosine in eight of nine comparisons and pooled whitening in three.} Dots show gains (blue) and losses (rust) in percentage points for (a) fixed common-basis standardization ($\eta=0$) minus raw cosine, (b) the same readout minus \ccw{} ($\eta=1$), and (c) tuned minus fixed standardization. Only (c) uses labels from the opposite fold. All fits use the same $1{,}000$ unlabeled COCO train2017 images (\cref{tab:largen-eta0}).}
\label{fig:eta}
\end{figure*}
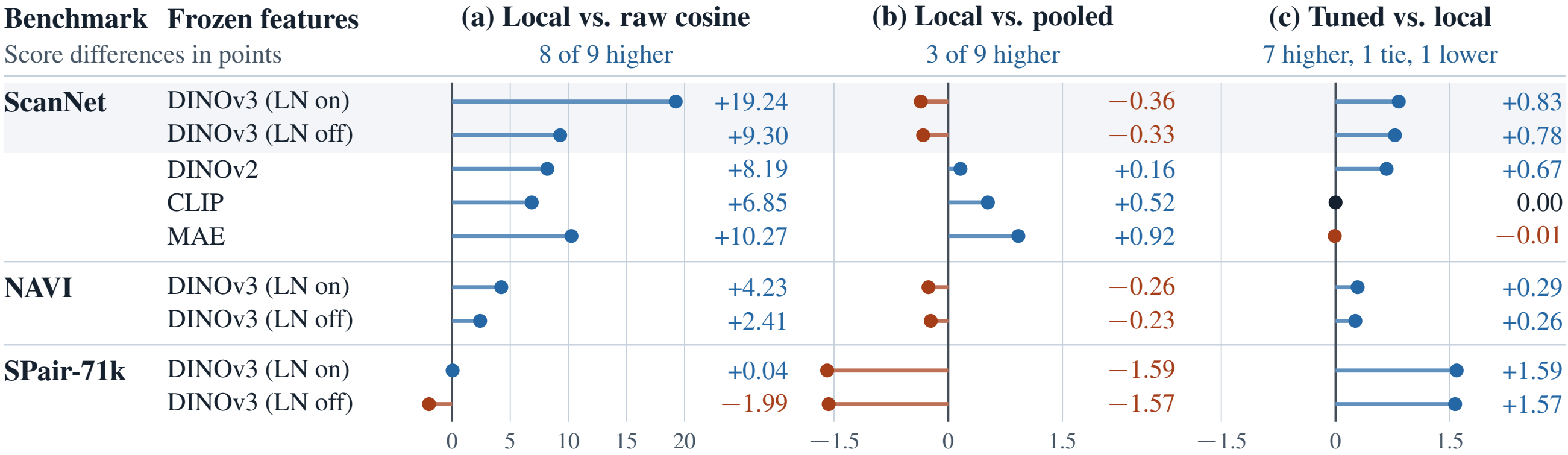

\subsection{What do local scales add without labels?}\label{sec:exp-eta}

To isolate local scaling, we compare fixed \ccbs{} ($\eta=0$) with raw cosine and pooled whitening ($\eta=1$) before tuning $\eta$ (\cref{fig:eta}).
We replace the COCO val2017 fit in \cref{tab:main} with nested samples of $1{,}000$ and $100{,}000$ COCO train2017 images or a million ImageNet images \citep{deng2009imagenet}.

\paragraph{Changing the baseline.}
Fixed local scaling beats raw in the same eight of nine cases across all three samples. With $1{,}000$ COCO images it beats pooling only for DINOv2, CLIP and MAE on ScanNet. For DINOv3 with LayerNorm, the $19.24$-point ScanNet gain over raw becomes a $0.36$-point loss against pooling. Tuning adds $0.83$ points over fixed local scaling.

\paragraph{Increasing the sample.}
With $100{,}000$ COCO images, local scaling beats pooling for all five ScanNet configurations. Their median gain from tuning falls from $0.67$ to $0.17$ points. ImageNet calibration again favors local scaling on ScanNet and pooling on SPair (\cref{tab:largen-eta0}).

\paragraph{Transferring the choice.}
Would a choice made on ScanNet transfer to SPair?
At $1{,}000$ COCO images both tasks favor pooling for both DINOv3 exports. At $100{,}000$, local scaling adds $0.71$ and $0.61$ points on ScanNet with and without LayerNorm but costs $1.14$ and $1.06$ on SPair (\cref{tab:largen-eta0}).

\paragraph{Does the export gap stay small?}
With \ccw{}, DINOv3's two scores differ by $0.06$ points on ScanNet, $0.06$ on NAVI and $0.02$ on SPair (\cref{tab:main}).
Across the four fits the largest gap is $0.14$ points, on ScanNet with $1{,}000$ COCO training images ($58.64$ versus $58.50$, \cref{tab:largen}).
All fits share evaluation pairs.

\subsection{What do matched pairs add?}\label{sec:exp-pairs}

Can synthetic pairs reveal which directions remain stable across views?
The clipped difference ratio fitted on warps exceeds \ccw{} in all eight ScanNet comparisons, by $0.30$ points for CLIP and $7.17$ for MAE (\cref{tab:main}).
It beats tuned global whitening in all eight NAVI comparisons but only one on SPair. 
Both tuned readouts use validation labels. Their weighting rules also differ, so the comparison cannot isolate the effect of pairs.

\section{Limitations}\label{sec:limitations}

\paragraph{What a small gap can hide.}
Similar recall can hide different matches and, on ScanNet and NAVI, different queries.
We lack paired errors for the fixed export gaps. The available errors for tuned whitening omit clustering and selection uncertainty (\cref{app:main-full}).
On SPair the nested COCO fits shift DINOv3's corrected scores by $0.43$ and $0.47$ points, exceeding its deficits to DINOv2 in \cref{tab:main}.
Without matching DINOv2 refits, the new ranking is unknown (\cref{tab:largen}).

\paragraph{Scope of the guarantee.}
The theorem concerns a shared invertible map and cell shifts on the fitted span. LayerNorm uses token-dependent scales and removes a direction. The ScanNet comparison also changes implementations, so we cannot isolate the effect of LayerNorm there.
A numerical floor or a change of rank can break exact invariance.
For DINOv3 with LayerNorm, the three additional fits project out the null direction. We cannot attribute differences between fits solely to the calibration sample.

\paragraph{Transfer without target labels.}
We tested transfer retrospectively for $\eta=0$ and $1$. Whether intermediate values transfer remains open.

\section{Conclusion}\label{sec:conclusion}

Two readouts can agree across exports yet rank encoders differently. We recommend reporting raw cosine alongside \emph{Center Then Whiten}.
The first tests the features as exported. The second asks how the comparison changes when cell offsets and a shared choice of axes no longer affect the angles on the fitted span.
If the ranking changes, centering alone helps locate the cause.
When the task needs position, test the cell mean as a separate input.

\clearpage
\section*{Impact Statement}

Benchmarks help practitioners choose features for a pipeline. Rankings can change with the readout, so the complete pipeline still needs to be tested under its intended conditions.

\section*{AI Disclosure Statement}

Generative AI assisted with manuscript preparation, literature review, developing and checking mathematical proofs, and writing analysis and visualization code.
Automated checks compared reported scores against the original tables and tested mathematical identities on synthetic data. The authors take full responsibility for the accuracy and integrity of this work.

\newpage
\appendix
\onecolumn
\section{Proofs and scope of the guarantees}\label{app:derivations}
We first separate the distance argument from the cosine prediction. We then prove uniqueness for one pooled covariance and the limit of any rule based on all cell covariances.

\subsection{Position in the distance and cosine margins}\label{app:ltc}\label{app:margin}

Write a token as $\phi_p=m_p+e_p$ with $\E[e_p]=0$ and $\Cov(e_p)=\Sigma_p$.
For a uniform cell $P$ independent of the image, $\E[e_P\mid P]=0$, so the cross terms in the second moment of $\phi_P-\mu=b_P+e_P$ vanish. This gives
$\Sigma=\E_P\Sigma_P+\E_P b_Pb_P^\top$.
A cell shift can change the second term even if we later subtract $m_p$ from each token.

Fix a query at $p$, its match at $q^\ast$ and a distractor at $q$.
For $j\in\{q,q^\ast\}$ put $\beta_{pj}=b_p-b_j$ and $\varepsilon_{pj}=e_p(x)-e_j(x')$.
If the pair law preserves the marginal means and covariances, expanding the second moment gives
\[
  \E\|L(\phi_p(x)-\phi_j(x'))\|^2
  =\|L\beta_{pj}\|^2+
  \tr\!\left(L(\Sigma_p+\Sigma_j-\Gamma_{pj}-\Gamma_{pj}^\top)L^\top\right),
\]
where $\Gamma_{pj}=\Cov(e_p(x),e_j(x'))$ under that law.
Subtracting the expression for $q^\ast$ from that for $q$ cancels $\Sigma_p$. The two cross terms have equal traces, giving \cref{eq:margin}.
Conditioning on visibility or a match can change the marginal moments. In that case the expression becomes
$\|L(\beta_{pj}+\E\varepsilon_{pj})\|^2+\tr(L\Cov(\varepsilon_{pj})L^\top)$.

For the actual cosine score, let $u,v_\ast,v_q$ denote the unit query, match and distractor vectors after the readout, all assumed defined. Put $a=\E u$, $h_j=\E v_j$ and $K_j=\Cov(u,v_j)$. Expanding both inner products gives
\begin{equation}\label{app:cos-margin}
  \E[u^\top v_\ast-u^\top v_q]=a^\top(h_\ast-h_q)+\tr(K_\ast-K_q).
\end{equation}
For an own-cell distractor with $h_q=a$ and $\|h_\ast\|=\|a\|$, the first term is $-\|h_\ast-a\|^2/2$.
Neither equality follows from centering. Even a zero-mean residual can have a nonzero mean direction.

\subsection{What fixes the origin and metric?}\label{app:posinv}

Under $\phi'_p=A\phi_p+c_p$, centering at the transformed mean leaves $Ae_p$, and the pooled residual covariance $S$ becomes $ASA^\top$.
For $S$ positive definite, $Q=(ASA^\top)^{-1/2}AS^{1/2}$ satisfies $QQ^\top=I$, so every whitened residual changes by this same $Q$.
Taking one global mean and covariance gives \cref{prop:inv} for a common shift.
For singular $S=FF^\top$ with $F$ of full column rank, a thin singular value decomposition $F=U\Lambda V^\top$ gives $(FF^\top)^{-1/2}F=UV^\top$ on its range.
Both this matrix and its counterpart for $AF$ have orthonormal columns. They take the same coordinates of each residual $Fu$ to the two whitened spans. Completing their columns to orthonormal bases gives one orthogonal map between the outputs, also for fixed linear combinations of those outputs.

\begin{lemma}[Preserving all cosines]\label{lem:cosine}
For full-support cell distributions and $D\ge2$, let $T_p$ and $T'_p$ be invertible affine corrections before and after refitting under invertible affine maps $g_p$.
They preserve all defined cosines exactly when $T'_p\circ g_p=\lambda_p Q T_p$ for one orthogonal $Q$ and positive cell scales $\lambda_p$.
\end{lemma}
\begin{proof}
Sufficiency follows by cancellation. Write $T'_p\circ g_p\circ T_p^{-1}(y)=B_py+d_p$.
From one cell choose $D$ independent vectors avoiding zero and its preimage.
Their normalized images have the same Gram matrix as the normalized originals, so one orthogonal $Q$ carries the original directions to the new ones.
Cosines against this basis fix the new direction of every other vector in every cell.
Thus $Q^\top(B_py+d_p)$ is a positive multiple of $y$ wherever both vectors are nonzero.
Full support allows all such comparisons by continuity.
Applying this fact to $y$ and $-y$ shows that $Q^\top d_p$ is parallel to every direction, hence zero.
Applying it to the coordinate vectors and their pairwise sums gives $Q^\top B_p=\lambda_p I$ with $\lambda_p>0$.
\end{proof}

\begin{corollary}[Unique scores from one pooled covariance]\label{cor:unique}
Suppose a deterministic rule sees only the cell means and $S=\E_p\Sigma_p\succ0$, and uses one invertible $L$ in $T_p(\phi)=L(\phi-o_p)$.
On full-support distributions with $D\ge2$, invariance under $\mathcal G_2$ is equivalent to $o_p=m_p$ and $L^\top L=aS^{-1}$ for some $a>0$.
\end{corollary}
\begin{proof}
At zero means and $S=I$, every common orthogonal $R$ fixes the inputs to the rule.
The lemma gives $L(R\phi-o_p)=\lambda_p QL(\phi-o_p)$ as an affine identity.
Setting $\phi=o_p$ and $R=-I$ forces $o_p=0$.
Absolute determinants in $LR=\lambda_p QL$ give $\lambda_p=1$.
Hence $R^\top L^\top LR=L^\top L$ for all $R$. Sign flips eliminate off-diagonal entries and permutations equalize the diagonal.
For general inputs, $g_p(\phi)=S^{-1/2}(\phi-m_p)$ reduces them to this case.
The lemma equates the zeros of the two affine maps and makes their linear parts equal up to scale and an orthogonal factor. This gives the stated origins and metric.
Conversely these give exactly the cosines of whitened residuals.
\end{proof}

Thus fixed positive shrinkage toward $(\tr S/D)I$ loses the universal guarantee, since for unequal eigenvalues the shrunk covariance is not proportional to $S$.
For raw cosine the lemma requires $c=0$ and $A$ scaled orthogonal.
For channel standardization take zero means and identity covariance in two dimensions.
The query $(1,0)$ prefers $(1,-2)$ to $(0,1)$.
Adding channel two to channel one and refitting the standard deviations maps $(x,y)$ to $((x+y)/\sqrt2,y)$, reversing the choice.

\subsection{The boundary for cell means and covariances}\label{app:limits}
We construct a metric for cell-specific gains, then show why any larger fixed group must fail.

\begin{proposition}[Positive cell scales]\label{prop:shape}
For $\Sigma_p\succ0$, let $M=\E_p[\Sigma_p/\det(\Sigma_p)^{1/D}]$.
Then $M^{-1/2}(\phi_p-m_p)$ preserves token cosines under $\mathcal G_2^+$.
\end{proposition}
\begin{proof}
For $g_p(\phi)=s_pA\phi+c_p$ with $s_p>0$, the transformed determinant root is $s_p^2|\det A|^{2/D}\det(\Sigma_p)^{1/D}$.
Thus $M'=|\det A|^{-2/D}AMA^\top$, and the outputs change by one orthogonal map times $s_p|\det A|^{1/D}$.
The scale cancels in each cosine. The same proof works in orthonormal coordinates on a common span of rank $r$ if each covariance is positive definite there, using exponent $1/r$.
\end{proof}
Interpolation before normalization can retain these scales. The midpoint of two coordinate vectors points along $(1,1)$, but doubling the first vector turns it toward $(2,1)$.

\begin{proof}[Proof of \cref{prop:nog3}]
At one cell $p$ turn the centered tokens by a half-turn in a plane $P$ of two covariance eigenvectors. All cell moments remain fixed, hence so do the corrections.
The corrected tokens at an untouched cell span $\R^D$ because the centered tokens span it and the correction is invertible affine. Indeed the differences of tokens already span it.
Cosines against those tokens determine each corrected direction at $p$.
Write $a$ and $u$ for the projections onto $P$ of $m_p-o_p$ and $\phi_p-m_p$.
If both corrected vectors are nonzero and the direction is preserved, applying $L_p^{-1}$ and projecting gives $a-u=t(a+u)$ for some $t>0$.
Thus $u$ lies in the span of $a$. The same follows if either vector vanishes, since then $a\pm u=0$.
This contradicts the assumption that the projected centered tokens span $P$.
\end{proof}

A strict enlargement of $\mathcal G_2^+$ might couple several cells.
To handle this without assuming that the group is closed, we first isolate elementary row additions.

\begin{lemma}\label{lem:normal}
For $D\ge2$, a normal subgroup of $\mathrm{GL}(D,\R)$ containing a nonscalar matrix contains every $E_{ij}(t)=I+t e_i e_j^\top$ with $i\ne j$.
\end{lemma}
\begin{proof}
For a nonscalar member $A$, choose $u$ such that $u,Au$ are independent.
Otherwise every vector would be an eigenvector, forcing $A$ scalar by considering sums.
Choose a linear functional $f$ with $f(u)=0$, $f(Au)=1$ and $a=f(A^{-1}u)\ne0$.
If $A^{-1}u$ lies in the indicated plane its $Au$ coefficient is nonzero, and otherwise its value can be prescribed independently.
With $[X,Y]=XYX^{-1}Y^{-1}$, normality puts $B=[A,I+tuf]$ in the subgroup.
Since $(uf)^2=0$, the restriction of $B$ to the invariant plane in basis $(u,Au)$ is
\[
  \begin{pmatrix}1&0\\ta&1\end{pmatrix}
  \begin{pmatrix}1&-t\\0&1\end{pmatrix}.
\]
It has determinant one and trace $2-t^2a$, so for large $|t|$ it has distinct real eigenvalues $\lambda,\nu$.
Choose a right eigenvector $x$ of $B$ for $\lambda$ and a left eigenfunctional $h$ for $\nu$.
Then $h(x)=0$, and $[B,I+xh]=I+(\lambda/\nu-1)xh$ belongs to the subgroup.
This is conjugate to every nonidentity $E_{ij}(t)$, since any nonzero rank-one square-zero map has a basis consisting of an image vector, its preimage and further kernel vectors. Rescaling the preimage supplies any nonzero coefficient.
\end{proof}

\begin{proposition}[Maximality]\label{prop:maximal}
For every group in \cref{thm:boundary}, standard Gaussian tokens at all cells already rule out invariance.
\end{proposition}
\begin{proof}[Proof of \cref{prop:maximal,thm:boundary}]
Strip off translations using $\mathcal G_2^+$ and call the group of linear tuples $K$.
Put $p\sim q$ if $A_p,A_q$ are proportional, allowing either sign, for every tuple in $K$.
If there is just one class, take a tuple outside $\mathcal G_2^+$, multiply by a common inverse to set one coordinate to $I$, and remove positive scales. Every coordinate is then $\pm I$ and both signs occur.

Otherwise fix $p$. For each $q$ outside its class, the kernel $K_q$ of projection at $q$ is normal in $K$.
Its projection at $p$ is normal in $\mathrm{GL}(D,\R)$ because $K$ contains every common basis change.
For a tuple witnessing $p\not\sim q$, left-multiply every coordinate by $A_q^{-1}$. The result lies in $K_q$ with nonscalar $p$-coordinate $A_q^{-1}A_p$. Thus the projection contains every elementary addition by \cref{lem:normal}.
This property passes to finite intersections. For two such normal subgroups, lift $E_{12}(1)$ at $p$ from one and $E_{21}(1)$ from the other.
Their commutator belongs to both and projects to a nonscalar matrix with leading block $\left(\begin{smallmatrix}3&-1\\1&0\end{smallmatrix}\right)$. Apply the lemma again and induct.

In this intersection we can therefore realize the following map at $p$,
\[
 R=(E_{12}(1)E_{21}(-1)E_{12}(1))^2=\operatorname{diag}(-1,-1,1,\ldots,1).
\]
The tuple has $I$ outside the class and scalar multiples of $R$ inside. Removing positive scales leaves only $\pm R$ inside, with $R$ at $p$.

In both cases we have orthogonal maps fixing all means and identity covariances, hence the fitted corrections.
An untouched cell forces $Q=I$ in \cref{lem:cosine}. At every cell we would then have $L_p A_p=\lambda_p L_p$ with $\lambda_p>0$, impossible at a cell with $-I$ or $R$.
\end{proof}

\subsection{Shared axes and matched pairs}\label{app:shared}
Two sources of extra structure can resolve alignment. The first restricts the allowed gains to axes identified from the data. The second uses cross-cell moments from pairs.

\begin{proposition}[Shared axes]\label{prop:sharedaxes}
Let $z_p=\Sbar^{-1/2}(\phi_p-m_p)$ and assume the positive-definite covariances $\Omega_p$ of $z_p$ commute on the retained span.
At $\eta=0$ exact common-basis standardization preserves cosines under positive cell-specific gains along the shared axes.
\end{proposition}
\begin{proof}
Commuting symmetric matrices preserve each other's eigenspaces, so successive orthogonal diagonalizations within these spaces give $\Omega_p=U\Lambda_pU^\top$ with one $U$.
The output is $\Lambda_p^{-1/2}U^\top z_p=U^\top\Omega_p^{-1/2}z_p$, so ties change the output by at most a common orthogonal factor.
Apply positive diagonal gains $G_p$ in these coordinates and put $B=\E_p G_p^2\Lambda_p$.
Refitting the pooled whitening in this frame, then standardizing, gives
\[
  (B^{-1}G_p^2\Lambda_p)^{-1/2}B^{-1/2}G_p U^\top z_p
  =\Lambda_p^{-1/2}U^\top z_p .
\]
Any other exact pooled whitening differs by a common orthogonal map. The gains here depend on the observed shared axes.
\end{proof}

More generally, choose $U$ orthogonal to minimize the sum of squared off-diagonal entries of $U^\top\Omega_p U$ over cells.
Under $\mathcal G_2$ all $z_p$ change by one orthogonal $Q$ and $\Omega'_p=Q\Omega_pQ^\top$.
If the optimum is unique up to signed permutations, $U'=QUP$ for one signed permutation $P$.
The shrunk diagonal variances satisfy $V'_p=P^\top V_pP$, so the outputs change by $P^\top$ for every admissible $\eta$.

\begin{proposition}[Alignment from matched pairs]\label{prop:sync}
Let $y_p=\Sigma_p^{-1/2}(\phi_p-m_p)$ with $\Sigma_p\succ0$. For fixed matched-pair laws on edges $(p,q)$, let $C_{pq}=\Cov(y_p,y_q)$ across paired views.
If orthogonal matrices $R_p$ maximizing $\sum_{(p,q)}\tr(R_p C_{pq}R_q^\top)$ are unique up to a common left orthogonal factor, then $R_p y_p$ preserves cosines under $\mathcal G_3$.
\end{proposition}
\begin{proof}
Separate whitening gives $y'_p=Q_p y_p$ and $C'_{pq}=Q_p C_{pq}Q_q^\top$ for orthogonal $Q_p$.
Thus $R'_p Q_p$ maximizes the original objective, so $R'_p Q_p=O R_p$ for a common orthogonal $O$.
\end{proof}

\subsection{Gaussian difference scores}\label{app:lr}
For a centered difference $d$ with Gaussian densities $f_W,f_B$ of positive-definite covariances $C_W,C_B$, direct substitution gives
\[
 -2\log\frac{f_W(d)}{f_B(d)}
 =\log\frac{\det C_W}{\det C_B}+d^\top(C_W^{-1}-C_B^{-1})d .
\]
Writing $C_B^{-1/2}C_W C_B^{-1/2}=U\diag(r_k)U^\top$, the quadratic term is $\sum_k(r_k^{-1}-1)(U^\top C_B^{-1/2}d)_k^2$.
It is a positive multiple of $\|C_B^{-1/2}d\|^2$ exactly when all $r_k$ equal one $r\in(0,1)$, equivalently $C_W=rC_B$.
Clipping negative weights and normalizing each token for cosine matching are additional choices.

\clearpage
\section{Matching and calibration protocol}\label{app:impl}
We keep the benchmark's matcher fixed and transform tokens before spatial sampling. We specify which examples determine the transformation and which determine its score.

\paragraph{Features.}
Following Probe3D \citep{elbanani2024probe3d}, we apply ImageNet RGB normalization even for LAION-CLIP and keep only patch tokens. DINO, iBOT, CLIP and both DINOv2 checkpoints use block 12 before final LayerNorm. We use the block-masked iBOT release. For MAE we use the pretrained checkpoint with normalized pixel targets and block 11 under Probe3D's indexing. MAE recomputes sinusoidal embeddings and CLIP resizes learned embeddings bicubically. Both DINOv3 exports use the same weights. Only the ScanNet export with LayerNorm uses \texttt{timm}. The others use the official implementation.

\paragraph{Geometric matching.}
We keep the $1{,}000$ nearest-neighbor matches per pair with highest confidence $1-d_1/d_2$, where $d_1,d_2$ are the two smallest cosine distances to valid targets. Thus the readout can change the selected queries.

\emph{ScanNet-1500.}
Images measure $480\times640$ pixels ($30\times40$ tokens). For DINOv2 we symmetrically zero-pad normalized inputs to $490\times644$ ($35\times46$ tokens). We sample bilinearly at valid depths on each $120\times160$ grid. We average the fraction of retained matches with reprojection error below ten grid pixels over the $1{,}500$ pairs.

\emph{NAVI.}
On Probe3D's wild test split, we draw ten sets of 555 source images with fixed seeds, each paired with a random view of the same object and scene within $120^\circ$. We score each of the $5{,}375$ distinct pairs once. We crop to the object box at $512\times512$, resizing bicubically to $448\times448$ for DINOv2. We upsample the $32\times32$ token maps bicubically to the $128\times128$ grid of 3D points. After applying the relative pose, we average recalls at 1, 2 and 5\,cm.

\paragraph{SPair-71k.}
We pad to a square, resize to 64 patches per side and normalize each transformed token to unit length. For each jointly visible keypoint we sample the source feature bilinearly and predict the target cell of highest cosine. We average correctness at the threshold in \cref{sec:setup} over keypoints within class, then equally over the 18 classes.

\paragraph{Calibration.}
For \cref{tab:main} we sample $1{,}000$ COCO val2017 images from a sorted file list with a fixed seed, center-crop to the benchmark aspect ratio and resize bilinearly. We extract features in single precision and accumulate moments in double precision, dividing cell sums by the image count. Global centering subtracts the mean of cell means. Per-cell standardization uses the cell mean and adds $10^{-6}$ times the mean variance across cells and channels to each variance before taking the square root.

\paragraph{Tuned comparisons.}
Global whitening uses the global mean and total covariance. After clipping negative eigenvalues to zero, we use \cref{eq:weights} with $\alpha\in\{0.001,0.003,0.01,0.1,0.3,0.6,0.8,0.9,1\}$. For the clipped difference ratio, $C_B=2\Sbar$. We estimate $C_W$ from differences of cell-centered tokens at known matches between two perspective warps of each image and tune shrinkage. For INSID3 we tune the synthetic input recipe and the rank of the subspace projected out \citep{insid3}.

\paragraph{Shared axes.}
To minimize squared off-diagonal entries we maximize $\sum_{p,k}(u_k^\top\Omega_p u_k)^2$ over orthonormal columns $u_k$ initialized with the eigenvectors of $\E_p[(\Omega_p-\E_q\Omega_q)^2]$. We run Riemannian gradient ascent with a Cayley retraction and Armijo backtracking for at most 500 iterations. The cap gives no optimality certificate. We reuse this fit for all $\eta\in\{0,0.01,0.1,0.3,0.6,0.9,1\}$.

\paragraph{Label access.}
Only the tuned columns use benchmark labels before scoring. We split by parity of the ScanNet pair index, the sorted unique NAVI pair list or the filename-sorted SPair pairs within each class. We maximize the score on one half and evaluate on the other, then swap and average. Ties favor greater shrinkage. For INSID3 they favor the original recipe, then smaller rank. Images can recur across halves.

\paragraph{Depth control.}
We fit \ccw{} on $1{,}000$ COCO training images. We scale content and optional mean blocks separately on the training support and fit ridge regression with an unpenalized intercept. We convert predictions to metres, align and average original and flipped views and compute per-image RMSE on the Eigen crop \citep{eigen2014depth}. Compared with raw features given the same mean input, corrected features with that input add $0.27$\,mm.

\clearpage
\section{Centering and calibration controls}\label{app:main-full}

Replacing one global mean with a mean at each cell improves seven of eight ScanNet scores, three on NAVI and four on SPair. Both fits use the same $1{,}000$ COCO val2017 images as \cref{tab:main}.

\begin{table}[H]
\caption{\textbf{Global and per-cell centering} (\%, better score in bold). $\Delta W$ gives tuned global whitening minus raw cosine in points, with one paired standard error in parentheses. Metrics follow \cref{tab:main}.}
\label{tab:centering-controls}
\centering\small
\setlength{\tabcolsep}{2.2pt}
\begin{tabular*}{\linewidth}{@{\extracolsep{\fill}}lrrr@{\hspace{1em}}rrr@{\hspace{1em}}rrr@{}}
\toprule
& \multicolumn{3}{c}{ScanNet-1500} & \multicolumn{3}{c}{NAVI} & \multicolumn{3}{c}{SPair-71k} \\
\cmidrule(lr){2-4}\cmidrule(lr){5-7}\cmidrule(l){8-10}
Features & Global & Cell & $\Delta W$ (SE) & Global & Cell & $\Delta W$ (SE) & Global & Cell & $\Delta W$ (SE) \\
\midrule
DINOv3 (LN on)  & 39.52 & \textbf{58.20} & 19.13 (0.42) & 57.79 & \textbf{60.57} & 4.64 (0.10) & 55.59 & \textbf{60.37} & 5.57 (0.16) \\
DINOv3 (LN off) & 50.02 & \textbf{57.23} & 9.05 (0.24) & 60.43 & \textbf{60.52} & 2.66 (0.08) & 59.08 & \textbf{59.50} & 2.61 (0.12) \\
DINO           & 34.33 & \textbf{37.64} & 5.21 (0.15) & \textbf{48.61} & 48.02 & 1.16 (0.04) & 26.81 & \textbf{27.01} & 2.08 (0.12) \\
iBOT           & 28.87 & \textbf{32.90} & 8.48 (0.20) & \textbf{49.70} & 49.54 & 1.58 (0.06) & 33.96 & \textbf{34.65} & 1.74 (0.12) \\
MAE            & 9.39 & \textbf{24.80} & 6.48 (0.18) & \textbf{38.80} & 36.63 & 1.58 (0.07) & \textbf{8.78} & 7.65 & 1.84 (0.09) \\
CLIP           & \textbf{15.32} & 12.78 & 6.26 (0.15) & \textbf{38.12} & 37.60 & 2.31 (0.06) & \textbf{14.82} & 13.31 & 3.36 (0.12) \\
DINOv2         & 27.67 & \textbf{31.59} & 6.93 (0.13) & \textbf{59.00} & 58.97 & 0.67 (0.03) & \textbf{57.86} & 57.76 & 1.28 (0.09) \\
DINOv2 (reg.)  & 32.27 & \textbf{34.95} & 6.85 (0.12) & 57.40 & \textbf{57.45} & 1.16 (0.05) & \textbf{54.96} & 54.81 & 1.60 (0.11) \\
\bottomrule
\end{tabular*}
\end{table}

\paragraph{Paired uncertainty.}
From raw cosine to tuned global whitening, DINOv3's margin with LayerNorm over DINOv2 moves from $-1.53\pm0.15$ to $+2.45\pm0.11$ points on NAVI and from $-1.87\pm0.22$ to $+2.41\pm0.19$ on SPair.
Against the other DINOv3 export on ScanNet it moves from $-9.82\pm0.28$ to $+0.26\pm0.04$. We compute margins before rounding.
Standard errors condition on the chosen shrinkage and ignore scene or object clustering. SPair combines ratio estimates over 18 classes. These errors do not apply to the fixed correction below.

\begin{table}[H]
\caption{\textbf{DINOv3 with and without final LayerNorm.} Below raw cosine we use \ccw{} with zero shrinkage. Scores are percentages. Gaps are absolute differences in points. Bold marks the largest corrected gap.}
\label{tab:largen}
\centering\small
\setlength{\tabcolsep}{3pt}
\begin{tabular*}{\linewidth}{@{\extracolsep{\fill}}lrrr@{\hspace{1.4em}}rrr@{\hspace{1.4em}}rrr@{}}
\toprule
& \multicolumn{3}{c}{ScanNet-1500} & \multicolumn{3}{c}{NAVI} & \multicolumn{3}{c}{SPair-71k} \\
\cmidrule(lr){2-4}\cmidrule(lr){5-7}\cmidrule(l){8-10}
Calibration images & LN on & LN off & Gap & LN on & LN off & Gap & LN on & LN off & Gap \\
\midrule
None (raw cosine)    & 39.04 & 48.87 & 9.83 & 57.02 & 58.91 & 1.89 & 54.84 & 56.88 & 2.04 \\
\midrule
COCO val2017 $10^3$   & 58.68 & 58.62 & 0.06 & 61.54 & 61.60 & 0.06 & 56.42 & 56.40 & 0.02 \\
COCO train2017 $10^3$ & 58.64 & 58.50 & \textbf{0.14} & 61.51 & 61.55 & 0.04 & 56.47 & 56.46 & 0.01 \\
COCO train2017 $10^5$ & 59.08 & 58.97 & 0.11 & 61.71 & 61.76 & 0.05 & 56.90 & 56.93 & 0.03 \\
ImageNet-1k $10^6$    & 58.44 & 58.41 & 0.03 & 61.96 & 62.03 & 0.07 & 56.67 & 56.69 & 0.02 \\
\bottomrule
\end{tabular*}
\end{table}

We take nested samples from a random ordering of COCO train2017 and the first million images from a random ordering of ImageNet-1k train. ImageNet changes both source and size. Between the nested COCO training sets, SPair scores rise by $0.43$ and $0.47$ points despite export gaps of at most $0.03$. We lack corresponding DINOv2 refits on SPair.

\begin{table}[H]
\caption{\textbf{Local scaling versus pooling} (\%). Pooled uses \ccw{} ($\eta=1$), Local fixes $\eta=0$ in common-basis standardization, and Tuned selects $\eta$ on the opposite fold.}
\label{tab:largen-eta0}
\centering\small
\setlength{\tabcolsep}{2.5pt}
\begin{tabular*}{\linewidth}{@{\extracolsep{\fill}}llrrr@{\hspace{1em}}rrr@{\hspace{1em}}rrr@{}}
\toprule
& & \multicolumn{3}{c}{COCO train2017 $10^3$} & \multicolumn{3}{c}{COCO train2017 $10^5$} & \multicolumn{3}{c}{ImageNet-1k $10^6$} \\
\cmidrule(lr){3-5}\cmidrule(lr){6-8}\cmidrule(l){9-11}
Task & Features & Pooled & Local & Tuned & Pooled & Local & Tuned & Pooled & Local & Tuned \\
\midrule
ScanNet & DINOv3 (LN on)  & 58.64 & 58.28 & 59.11 & 59.08 & 59.79 & 59.96 & 58.44 & 59.08 & 59.29 \\
        & DINOv3 (LN off) & 58.50 & 58.17 & 58.95 & 58.97 & 59.58 & 59.75 & 58.41 & 59.05 & 59.18 \\
        & DINOv2         & 35.56 & 35.72 & 36.39 & 35.75 & 36.22 & 36.67 & 35.23 & 35.70 & 36.12 \\
        & CLIP           & 20.18 & 20.70 & 20.70 & 20.27 & 20.97 & 20.96 & 20.07 & 20.73 & 20.73 \\
        & MAE            & 18.87 & 19.79 & 19.78 & 18.90 & 19.93 & 19.92 & 18.81 & 19.89 & 19.89 \\
\midrule
NAVI    & DINOv3 (LN on)  & 61.51 & 61.25 & 61.54 & 61.71 & 61.69 & 61.78 & 61.96 & 61.94 & 62.01 \\
        & DINOv3 (LN off) & 61.55 & 61.32 & 61.58 & 61.76 & 61.75 & 61.82 & 62.03 & 62.03 & 62.07 \\
\midrule
SPair   & DINOv3 (LN on)  & 56.47 & 54.88 & 56.47 & 56.90 & 55.76 & 56.90 & 56.67 & 55.65 & 56.67 \\
        & DINOv3 (LN off) & 56.46 & 54.89 & 56.46 & 56.93 & 55.87 & 56.92 & 56.69 & 55.66 & 56.69 \\
\bottomrule
\end{tabular*}
\end{table}

\end{document}